\documentclass[10pt,twocolumn,letterpaper]{article}

\usepackage{cvpr}              % To produce the CAMERA-READY version
\usepackage{graphicx}
\usepackage{cuted}    % strip 环境
\usepackage{caption}  % \captionof

\definecolor{cvprblue}{rgb}{0.21,0.49,0.74}
\usepackage[pagebackref,breaklinks,colorlinks,allcolors=cvprblue]{hyperref}

\def\confName{CVPR}
\def\confYear{2027}

\title{Truth from Dreams: Reconciling Generated and Real Views for Monocular Dynamic Gaussian Splatting}

\author{
    Zijia Dai\textsuperscript{1}\hspace{2pt}
    Yongqi Mao\textsuperscript{2}\hspace{2pt}
    Zhishuo Liu\textsuperscript{4}\hspace{2pt}
    Wei Xu\textsuperscript{3}\hspace{2pt}
    Qifeng Chen\textsuperscript{6}\hspace{2pt}
    Laurent Kneip\textsuperscript{5}\hspace{2pt}
    Guotao Meng\textsuperscript{3}
    \\[2pt]
    \textsuperscript{1}ShanghaiTech University \quad
    \textsuperscript{2}Zhejiang University \quad
    \textsuperscript{3}Manifold Tech \\
    \textsuperscript{4}University of Cambridge \quad
    \textsuperscript{5}ETH \quad
    \textsuperscript{6}HKUST
}

\begin{document}
\maketitle
\begin{strip}
    \centering
    \includegraphics[width=\linewidth]{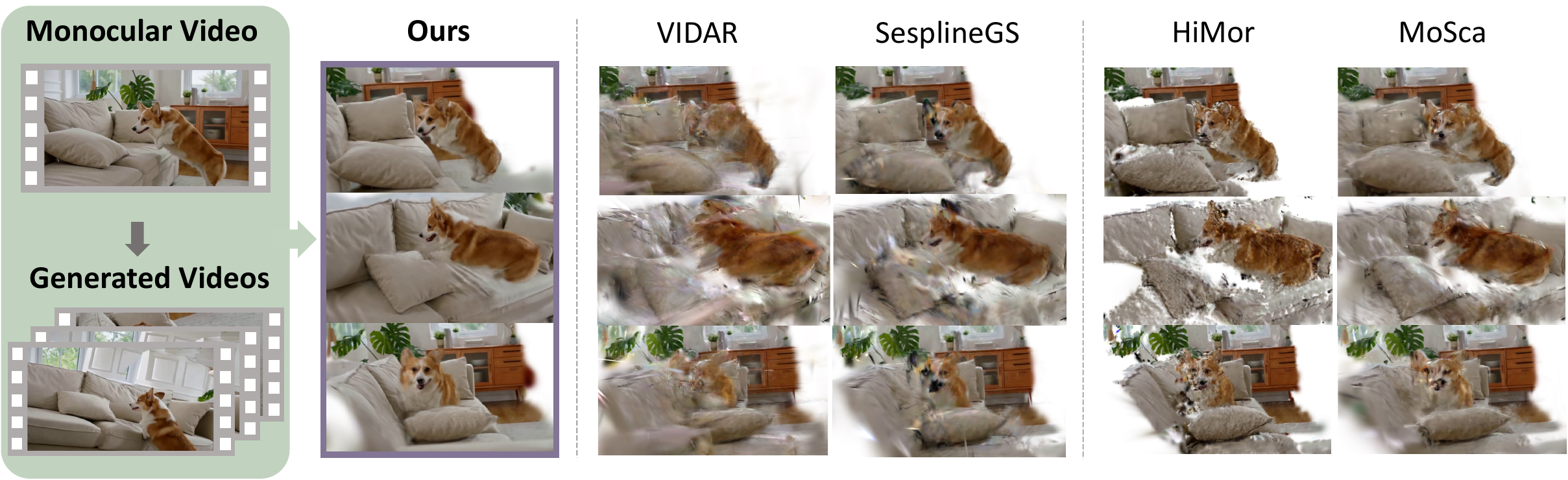}

    \captionsetup{hypcap=false}
    \captionof{figure}{
        \textbf{Dynamic Gaussian Splatting from monocular video.}
By reconciling generated views with real observations, our method
reconstructs dynamic scenes with expanded novel-view coverage.
Compared with HiMoR~\cite{himor}, MoSca~\cite{lei2025mosca}, and
the generative-prior-based methods ViDAR~\cite{nazarczuk2026vidar}
and SesplineGS~\cite{zhang2026sespline}, our method produces more
faithful reconstructions from novel viewpoints.}
    \captionsetup{hypcap=true}
    \label{fig:teaser}
\end{strip}
% Abstract (should be less than 200 words):
% 1. Motivation: Task description / why is it important?
% 2. Challenge: Why is problem so difficult?
% 3. Trends: How does SotA approach it? What's missing?
% 4. Method: How do you solve it? Contributions!
% 5. What do the results say? (quantitative results)
\begin{abstract}
Monocular dynamic reconstruction is severely ill-posed, as each dynamic region is observed from a single viewpoint per time step. Camera-controlled video generation can fill in missing views, but its hallucinations can corrupt reconstruction. Therefore, we present Truth from Dreams, a framework that uses generated videos as pseudo observations for monocular dynamic Gaussian Splatting. We place virtual cameras around the dynamic content within a bounded angular deviation from the input views, and generate novel-view videos sequentially. A shared 4D point cloud conditions each generation step and is progressively expanded with generated pixels selected using geometric confidence and view-level consistency. During reconstruction, a learnable real-view visibility scales each Gaussian’s opacity only in input views, absorbing conflicts between input and generated supervision while preserving observed textures. Experiments on DyCheck and N3DV show improved reconstruction quality, especially under large viewpoint deviations. Further experiments with different dynamic Gaussian Splatting frameworks and video generation models demonstrate the generality of our approach.
\end{abstract}    

\section{Introduction}
\label{sec:intro}

Reconstructing dynamic 3D scenes from casually captured videos is a long-standing goal in computer vision, with applications in AR/VR, content creation, and world models. Multi-view capture systems~\cite{joo2015panoptic, li2022n3dv} can produce high-fidelity reconstructions, but their cost and controlled capture environments limit their accessibility. Monocular videos, in contrast, can be recorded with handheld devices and are easy to obtain. This makes \emph{monocular} dynamic reconstruction, and especially monocular Dynamic Gaussian Splatting (DGS), both practical and meaningful.

Recent monocular Dynamic Gaussian Splatting reconstruction methods use tracks, to constrain the evolution of dynamic scenes\cite{wang2025shape, himor,lei2025mosca}. These priors improve temporal consistency, but they mainly propagate information available in the input video. Regions that remain unobserved are therefore difficult to reconstruct, limiting the range of viewpoints from which the scene can be rendered. Generative models offer a promising way to supplement these missing observations. Recent works extend such priors to dynamic scenes by supervising dynamic Gaussian representations with generated views~\cite{nazarczuk2026vidar} or regularizes unseen regions with a multi-view SDS prior \cite{zhang2026sespline}. Camera-controlled video generation models~\cite{lin2026vista4d,mao2026manifold4d} further enable the synthesis of temporally coherent videos along specified trajectories. Moreover, SparseCam4D\cite{pan2026sparsecam4d} leverage the video generation model for multi-view dynamic reconstruction. 

However, incorporating generated views into monocular Dynamic Gaussian Splatting remains challenging. First, independently generated videos may differ across viewpoints, while sequential generation can propagate errors as new views are added. Second, even when generated content is plausible, its texture may not exactly match the input video or other generated views. Directly fitting these inconsistent observations with a shared reconstruction encourages the model to compromise between them, potentially blurring textures in regions visible in the input video. The challenge is therefore to \emph{expand viewpoint coverage with generated observations while maintaining cross-view consistency and preserving the fidelity of the observed views}.

% % 这里写我们设计了一种独特的相机摆放机制，考虑到如何尽可能扩充novel view让4dgs重建更好，并且在生成模型能力范围内（因为如果生成视角过于偏离source cam，导致点云残缺，会更容易生成出幻觉获与原物体不一致的情况）。那么我们是怎么样摆放的呢-》我们选取的轨迹和source cam一致，但是我们的虚拟相机均匀分布在一个正对场景的围绕着source cam的椭圆形弧上。这样的设计可以让生成出来的的视频质量尽可能高，同时满足4dgs训练需求。
We introduce \emph{Truth from Dreams} (TfD), a framework that turns camera-controlled video generations, \ie, \emph{dreams} of unseen viewpoints, into a faithful 4D Gaussian reconstruction, the \emph{truth} of the dynamic scene, while staying anchored to the real observations. Virtual cameras must balance viewpoint coverage against the capability of the video generator: as a trajectory deviates from the source camera, the point-cloud render becomes increasingly incomplete and the generated content more susceptible to to hallucination. We therefore obtain each virtual trajectory by rotating the source trajectory around the dynamic object. The object thus keeps its framing and distance from the camera while being viewed from a new direction, and the rotation angle is bounded so that the point-cloud renders remain reliable for generation. Novel-view videos are then generated sequentially through a consistent merging scheme that maintains a 4D point cloud as a shared scene state. After each step, input-view depth and color are retained in co-visible regions, and generated points are added only when their depth confidence exceeds a threshold that adapts to the semantic feature consistency with the source video. The updated point cloud conditions the next generation step,
progressively expanding the geometric reference while limiting error accumulation.

During the optimization of Dynamic Gaussian Splatting, we introduce inconsistency absorption:
each Gaussian is assigned a learnable real-view visibility
that scales its opacity only when rendering input views,
while generated views are supervised with the original opacity.
Optimized by the input-view losses, the visibility suppresses inconsistent generated content on observed views without discarding generated-view supervision, thereby preserving input-view textures.

Our contributions are summarized as follows:
\begin{itemize}

    \item We propose a virtual camera placement strategy and a consistent merging scheme for sequential novel-view generation to reconcile generated and real views for monocular Dynamic Gaussian Splatting. By maintaining an initial 4D point cloud and selectively merging generated observations, our method expands viewpoint coverage while preserving spatio-temporal consistency across generated views.

    \item We introduce an inconsistency absorption mechanism that assigns each Gaussian a learnable real-view visibility, mitigating conflicts between input and generated observations and reducing texture blur in the observed views while retaining supervision from generated viewpoints.
    
    \item Experiments on DyCheck and N3DV show that our framework improves different reconstruction backbones with different video generators, with the largest gains under large viewpoint deviations. The code will be released upon the paper acceptance.
\end{itemize}

\begin{figure*}[t]
    \centering
    \includegraphics[width=\linewidth]{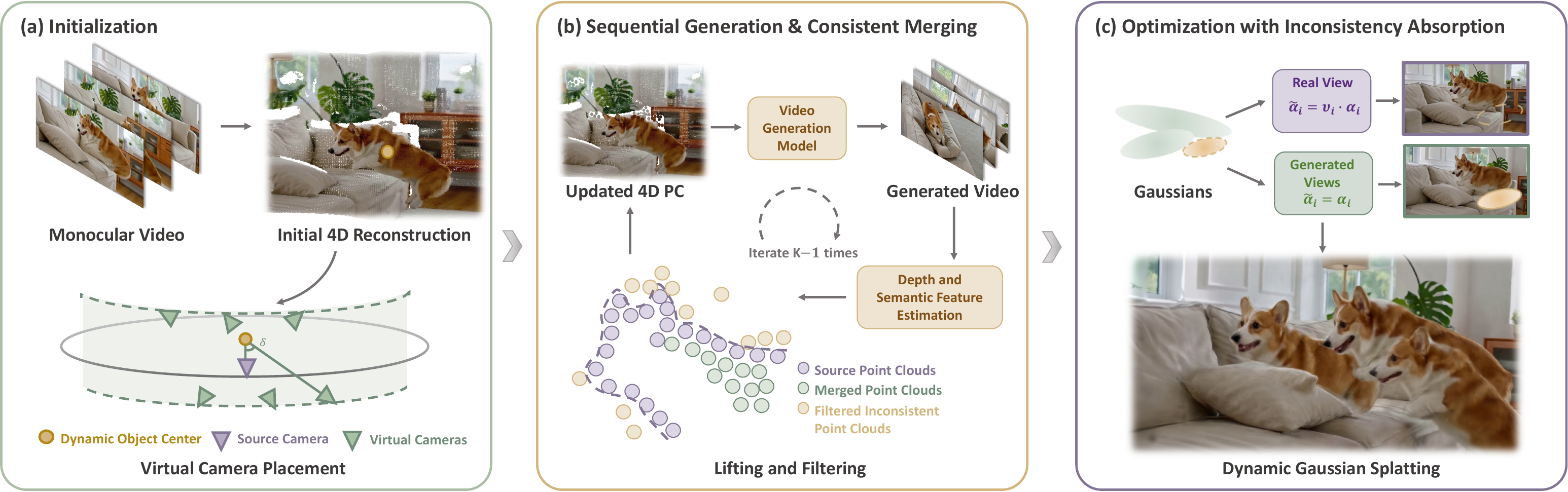}
    \caption{
    \textbf{Overview of Truth from Dreams.}
    (a) Given a monocular video, we build an initial 4D reconstruction and place virtual cameras by rotating the source trajectory around the dynamic object center within a bounded angular deviation $\delta$.
    (b) Along each virtual trajectory, the video generation model is conditioned on renders of the current 4D point cloud. We estimate depth and semantic features for the generated video, lift newly revealed pixels into 3D, and merge only those consistent with the source video. The updated point cloud conditions the next trajectory, and this process repeats for the remaining $K-1$ trajectories.
    (c) We optimize dynamic Gaussians with both real and generated views. A learnable real-view visibility $v_i$ scales each Gaussian's opacity only when rendering real views, which absorbs conflicts between the two sources of supervision.
    }
    \label{fig:pipeline}
\end{figure*}

\section{Related Work}
\label{sec:rela}

\paragraph{Monocular dynamic reconstruction.}
Dynamic novel-view synthesis has evolved from deformable neural radiance fields~\cite{pumarola2020d,park2021nerfies,park2021hypernerf,li2021neural} to dynamic Gaussian Splatting~\cite{yang2024deformable,Wu_2024_CVPR,huang2024sc,dai2026fasteventdgs}. To address the ambiguity of monocular observations, recent methods combine point tracks and depth estimates with compact motion representations, such as SE(3) motion bases~\cite{wang2025shape}, 4D motion scaffolds~\cite{lei2025mosca}, and hierarchical motion trees~\cite{himor}. These priors help maintain temporal coherence, but regions insufficiently observed in the input video remain difficult to reconstruct. Consequently, rendering quality often degrades as the viewpoint moves away from the input trajectory~\cite{gao2022monocular}.

\paragraph{Generative priors for reconstruction.}
Camera-controlled video diffusion models can generate or re-render videos along specified trajectories~\cite{BaiReCamMaster,YuTrajectoryCrafter,ren2025gen3c,mao2026manifold4d,lin2026vista4d}. For static scenes, generative models provide pseudo observations~\cite{gao2024cat3d,yu2024viewcrafter,liu2026reconx} or repair rendering artifacts~\cite{liu2024enhancer,wu2025difix3d+}. For dynamic scenes, CAT4D~\cite{Wu_2025cat4d}, Vivid4D~\cite{huang2025vivid4d}, and ViDAR~\cite{nazarczuk2026vidar} use generated content to supervise 4D reconstruction, whereas SesplineGS regularizes unseen regions with a multi-view SDS prior\cite{zhang2026sespline}. While generated views can reveal content missing from the input, they may also be inconsistent with the observed scene or with one another. In our framework, a progressively updated 4D point cloud provides a shared reference for sequential generation. We anchor its covisible regions to the input observations and use depth confidence and feature consistency to filter generated point additions.

\paragraph{Handling inconsistent observations.}
%TODO: check these citation
Robust reconstruction methods address variations or distractors in input images through per-image appearance embeddings~\cite{martin2021nerf}, robust losses~\cite{sabour2023robustnerf}, or uncertainty modeling~\cite{sabour2025spotlesssplats,kulhanek2024wildgaussians}. Our setting introduces a different source of inconsistency: generated views provide useful supervision for novel viewpoints, but their textures may disagree with the input video in covisible regions. Rather than requiring a shared representation to fit both observations equally, we assign each Gaussian a learnable visibility that applies only to input-view rendering. This allows the reconstruction to reduce the influence of conflicting generated content on the input views while retaining supervision from generated views.
\section{Method}
\label{sec:method}
Given a casually captured monocular video, our goal is to reconstruct the underlying dynamic scene with 3D Gaussian Splatting, enabling novel-view synthesis at arbitrary timestamps and from viewpoints that deviate substantially from the input camera trajectory. As illustrated in Fig.~\ref{fig:pipeline}, we first estimate cameras, depth and dynamic mask from the input video and build an initial 4D point cloud(Sec.~\ref{sec:prelim}). We then place virtual cameras around the dynamic objects (Sec.~\ref{sec:place}) and generate novel-view videos along them. The generated views are progressively merged into the shared 4D point cloud, which conditions subsequent generation steps while remaining anchored to the input observations (Sec.~\ref{sec:merging}). Finally, we optimize the dynamic Gaussians from initialization using both input and
generated views, with inconsistency absorption reducing conflicting supervision on the input views (Sec.~\ref{sec:optim}).

\subsection{Preliminaries}
\label{sec:prelim}

\paragraph{Dynamic scene reconstruction.}
Given a monocular video $\mathcal{I}=\{I_n\}_{n=1}^{N}$, we aim to reconstruct a dynamic scene that can be rendered from novel viewpoints at arbitrary timestamps. We represent the scene as a set of static and dynamic 3D Gaussians $\mathcal{G}$. At time $t$, the state of a Gaussian is
\begin{equation}
g_i(t)=\bigl(\boldsymbol{\mu}_i(t),\mathbf{R}_i(t),
\mathbf{s}_i,\alpha_i,\mathbf{a}_i\bigr),
\end{equation}
where $\boldsymbol{\mu}_i(t)$ and $\mathbf{R}_i(t)$ denote its position and orientation, and $\mathbf{s}_i$, $\alpha_i$, and $\mathbf{a}_i$ denote its scale, opacity, and appearance parameters. For dynamic Gaussians, a motion representation maps their canonical attributes to the corresponding state at time $t$. The resulting Gaussians are projected and alpha-composited to render $\mathcal{R}$ an image from camera with intrinsic $\mathbf{K}$ and extrinsic $\mathbf{E}$:
\begin{equation}
    \hat{I}=\mathcal{R}(\mathcal{G},t,\mathbf{K},\mathbf{E}).
\end{equation}

We implement our method on HiMoR~\cite{himor} and MoSca~\cite{lei2025mosca}, which use different motion representations. For HiMoR, it models motion with a coarse-to-fine tree, where each Gaussian transformation is blended from its nearest leaves. For MoSca, the Dynamic Gaussians are attached to the scaffold and deformed according to the motion of nearby scaffold nodes. The scaffold and Gaussian parameters are optimized using MoSca's reconstruction and motion regularization objectives.

Both backbones produce an initial dynamic scene that fits the input video but remains under-constrained in sparsely observed regions. Such regions may exhibit missing geometry, floaters, or blurred textures in novel views. We use these initial reconstructions as the starting point for our method. 

\paragraph{Camera-controlled video generation.}
Video reshooting models~\cite{lin2026vista4d,mao2026manifold4d} produce a dynamic video along a target trajectory. They use per-frame depth, camera parameters, and dynamic masks to back-project source pixels into 3D space. Static points are accumulated across frames, while dynamic points are retained at their corresponding timestamps. We denote the resulting 4D point cloud constructed from the input video by $\mathcal{C}^{(0)}$. We adopt Manifold4D~\cite{mao2026manifold4d} and Vista4D~\cite{lin2026vista4d} to demonstrate that our framework is not tied to either model and can be used with other compatible camera-controlled video generators. However, these methods rely on the warped point clouds to provide geometric guidance. When the target viewpoint deviates substantially from the source views, the geometric guidance can become incomplete or distorted due to the view coverage of the input video. As a result, the generated content may suffer from hallucinations and spatio-temporal inconsistencies.

\begin{figure}[t]
    \centering
    \includegraphics[width=0.8\linewidth]{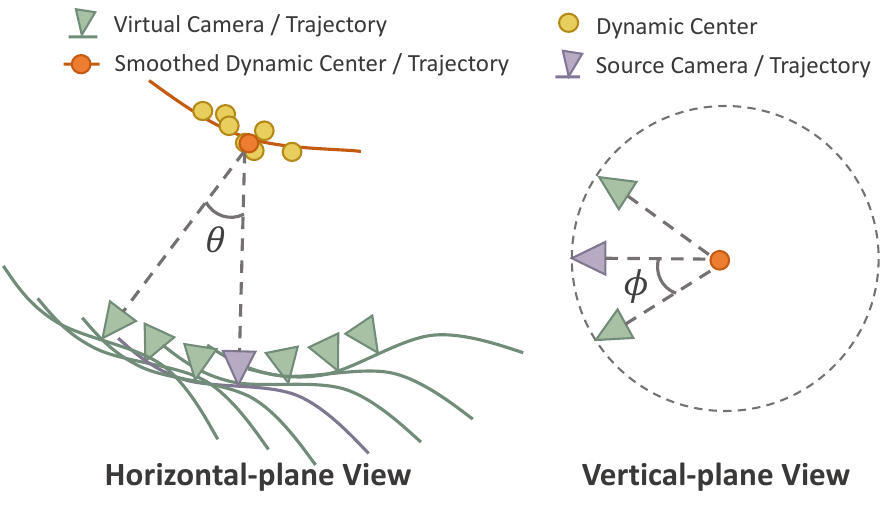}
    \caption{Virtual trajectories are obtained by rotating the source trajectory around the smoothed dynamic center by azimuth $\theta$ and elevation $\phi$.}
    \label{fig:cam_place}
\end{figure}
\subsection{Virtual Camera Placement}
\label{sec:place}
Virtual cameras face a trade-off: the generator is more reliable when the
target view stays close to the source camera and keeps a similar framing, whereas reconstruction benefits more from directions the input never covers, as each dynamic region is otherwise seen from only one viewpoint per time step.
We therefore construct each virtual trajectory by rotating the source
trajectory around the dynamic objects. The virtual camera thus moves with the
source camera, providing a synchronized second viewpoint of the dynamic
content with a reliable conditioning render at every frame.

We denote $\mathbf{R}_n$ and $\mathbf{c}_n$ as the camera-to-world rotation and camera center of the source frame $n$, and  $\mathbf{o}_n$ is the
temporally smoothed center of the dynamic objects. Given an azimuth
$\theta$ and an elevation $\phi$, we define the offset rotation as
\begin{equation}
\mathbf{R}_{\mathrm{off}}(\theta,\phi)
=
\mathbf{R}(\mathbf{u},\theta)
\mathbf{R}(\mathbf{h},-\phi),
\end{equation}
where $\mathbf{u}$ is the gravity-aligned vertical axis in world
coordinates, and $\mathbf{h}$ is the first camera's right axis
projected onto the plane orthogonal to $\mathbf{u}$ and normalized.
\begin{equation}
\mathbf{c}'_n
=
\mathbf{o}_n+
\mathbf{R}_{\mathrm{off}}(\mathbf{c}_n-\mathbf{o}_n),
\qquad
\mathbf{R}'_n
=
\mathbf{R}_{\mathrm{off}}\mathbf{R}_n,
\end{equation}
where $\mathbf{c}'_n$ and $\mathbf{R}'_n$ are the center and rotation
of the virtual camera. This transformation preserves the position of
the dynamic center in the camera coordinate system while changing the
viewing direction.

As illustrated in Fig.~\ref{fig:cam_place}, we measure the deviation
of a virtual trajectory from the source using the viewing-angle
difference at dynamic points. For a dynamic point
$\mathbf{p}\in\mathcal{D}_n$ at frame $n$, this difference is
\begin{equation}
\gamma_n(\mathbf{p})
=
\angle\bigl(
\mathbf{c}_n-\mathbf{p},\,
\mathbf{c}'_n-\mathbf{p}
\bigr).
\end{equation}
For each frame, we find the smallest angle that covers most of its
dynamic points, and define $\delta(\theta,\phi)$ as the maximum frame-level deviation over the input video. 

We arrange $K$ virtual cameras in a zigzag pattern around the
dynamic objects, with azimuths uniformly spaced in
$[-\theta_{\max},\theta_{\max}]$ and elevations alternating between
$+\phi_{\mathrm{up}}$ and $-\phi_{\mathrm{down}}$. We determine these
angles for each scene using the viewing-angle deviation $\delta$, which depends on the size and position of the dynamic
objects relative to the camera.
First, at zero azimuth, we find the largest upward and downward
offsets for which $\delta\le 30^\circ$. We then impose a minimum
upward offset to provide coverage of the dynamic objects upper surface and limit the downward offset to keep the camera above the estimated floor. With these elevation offsets fixed, we find the largest $\theta_{\max}$ such that all planned trajectories satisfy
$\delta(\theta_i,\phi_i)\le 60^\circ$. This layout uses elevation to
increase vertical coverage while relying primarily on azimuth to
expand the viewing range. Further details are provided in the
supplementary material.

\subsection{Consistent Merging}
\label{sec:merging}

If each virtual trajectory were generated independently, the generator would be free to synthesize the unseen regions differently. We therefore generate the trajectories one at a time and update the 4D point cloud, starting from $\mathcal{C}^{(0)}$ which is built from the source video (\cref{sec:prelim}). At step $k$, we project $\mathcal{C}^{(k-1)}$ along the $k$-th trajectory and condition the generator on the geometry guidance video together with the source video. A coverage mask $A_n$ and a depth map $D^{\mathrm{r}}_n$ for each frame can also be obtained from this process. We selectively merge pixels from the generated video into the point cloud to form
$\mathcal{C}^{(k)}$, which conditions subsequent generation steps.
For clarity, we omit the step index $k$ from frame-level quantities
below.

\paragraph{Depth alignment.}
For each generated video, we estimate per-frame depth
$D^{\mathrm{g}}_n$ and confidence $c^{\mathrm{g}}_n$ using
VGGT-Omega~\cite{vggt-omega}, with the camera poses fixed. We align
$D^{\mathrm{g}}_n$ to the depth $D^{\mathrm{r}}_n$ by a
robust scale fit over pixels covered by $A_n$, yielding
$\hat{D}_n$. We also normalize the confidence to
$\hat{c}_n\in[0,1]$.

\paragraph{Filtering.}
We consider pixels not covered by $\mathcal{C}^{(k-1)}$ for merging.
Since these newly revealed pixels cannot be directly verified against
the source video, we select them using geometric confidence and
view-level consistency with the source.

For a generated pixel $\mathbf{x}$ at frame $n$, let
$\pi_n(\mathbf{x})$ denote its reprojection into the corresponding
source frame using $\hat{D}_n$. We define the covisible set
$\mathcal{V}_n$ as the generated pixels whose reprojections fall
inside the source frame and whose reprojected depths are consistent
with the source depth. We compute a view-level consistency score
over all covisible pixels in the video:
\begin{equation}
\bar{S}
=
\frac{1}{N_{\mathrm{cov}}}
\sum_{n}\sum_{\mathbf{x}\in\mathcal{V}_n}
\max\!\left(
0,\,
\cos\bigl(
\mathbf{f}_n(\mathbf{x}),
\mathbf{f}^{\mathrm{s}}_n(\pi_n(\mathbf{x}))
\bigr)
\right),
\end{equation}
where $N_{\mathrm{cov}}=\sum_n|\mathcal{V}_n|$ is the total number of
covisible pixels across the video. $\mathbf{f}_n$ and $\mathbf{f}^{\mathrm{s}}_n$ are DINOv3
features~\cite{simeoni2025dinov3} of the generated and source frames,
upsampled with AnyUp~\cite{wimmer2026anyup}. Since the reprojection
depends on $\hat{D}_n$, the score reflects both appearance and
geometric consistency. We merge a candidate pixel if
$\hat{c}_n(\mathbf{x})\ge\tau/\bar{S}$, where $\tau$ is the base
confidence threshold, requiring higher confidence for views with
lower consistency.

\subsection{Optimization}
\label{sec:optim}

\paragraph{Inconsistency Absorption.}
\label{sec:absorb}
Generated views are not guaranteed to be consistent with the real
observations. Besides gross conflicts, such as hallucinated content that
contradicts the captured frames, they often deviate from real views in
fine-grained texture. When both supervise the same Gaussians, the optimizer
is forced to compromise, which either retains artifacts or averages the two
appearances into blur.
Rather than discarding the inconsistent supervision, we let the
representation absorb it. Each Gaussian is assigned a learnable real-view
visibility $v_i$, which scales its opacity only when rendering real views:
\begin{equation}
\tilde\alpha_i(\pi)=
\begin{cases}
\alpha_i\, v_i, & \pi\in\Pi_{\mathrm{real}},\\
\alpha_i, & \pi\in\Pi_{\mathrm{gen}},
\end{cases}
\qquad v_i=\sigma(\gamma_i),
\end{equation}
where $\Pi_{\mathrm{real}}$ and $\Pi_{\mathrm{gen}}$ denote the real and
generated cameras. All losses are computed with $\tilde\alpha$, so $v$ is
optimized only by the real-view losses. Gaussians that serve only the
generated views thus become invisible in real views. They absorb the
inconsistency: the generated supervision is still fitted, while the
remaining Gaussians reproduce the captured appearance instead of a
compromise between the two. As $v$ is initialized close to one, Gaussians
never observed by a real camera are unaffected. After training, $v$ is
baked into the opacity, yielding a
standard Gaussian representation without extra parameters.

\paragraph{Optimization detail.}
We optimize the dynamic Gaussian representation from initialization
using both the input video and the generated novel-view videos.
Following the objectives of the chosen reconstruction backbone, our
training loss can be summarized as
\begin{equation}
\begin{aligned}
\mathcal{L}
={}& \lambda_{\mathrm{rgb}}\mathcal{L}_{\mathrm{rgb}}
  + \lambda_{\mathrm{depth}}\mathcal{L}_{\mathrm{depth}} \\
  &+ \lambda_{\mathrm{track}}\mathcal{L}_{\mathrm{track}}
  + \lambda_{\mathrm{motion}}\mathcal{L}_{\mathrm{motion}}
  + \mathcal{L}_{\mathrm{other}}.
\end{aligned}
\label{eq:training_loss}
\end{equation}
Here, $\mathcal{L}_{\mathrm{rgb}}$ supervises rendered images with
the real and generated video frames. $\mathcal{L}_{\mathrm{depth}}$
and $\mathcal{L}_{\mathrm{track}}$ provide geometric and motion
supervision, while $\mathcal{L}_{\mathrm{motion}}$ groups the
backbone-specific motion regularizers, including rigidity and
temporal constraints. $\mathcal{L}_{\mathrm{other}}$ collects the
remaining terms used by the respective backbone, such as foreground
mask supervision in HiMoR. Each term is computed where the
corresponding supervision is available. Each $\lambda$ weights the corresponding term and follows the default setting of the respective backbone.

We retain the original loss formulations and weights of
HiMoR~\cite{himor} and MoSca~\cite{lei2025mosca}. Our inconsistency
absorption mechanism does not introduce an additional loss term;
instead, it changes the opacities used to render input views, as
defined in Eq.~(5). The real-view visibility is therefore optimized
through the input-view losses, while generated views supervise the
Gaussians using their original opacities. During training, we sample
real and generated views at a ratio of $2{:}1$.

\begin{figure*}[t]
    \centering

    % Image and column-title commands
    \newcommand{\gridimg}[1]{%
        \includegraphics[width=0.135\linewidth]{#1}%
    }
    \newcommand{\gridtitle}[1]{%
        \makebox[0.135\linewidth][c]{\textbf{#1}}%
    }

    % Column titles
    \gridtitle{HiMor\cite{himor}}\hfill
    \gridtitle{MoSca\cite{lei2025mosca}}\hfill
    \gridtitle{VIDAR\cite{nazarczuk2026vidar}}\hfill
    \gridtitle{SesplineGS\cite{zhang2026sespline}}\hfill
    \gridtitle{Ours(HiMor)}\hfill
    \gridtitle{Ours(MoSca)}\hfill
    \gridtitle{GT}

    \vspace{2pt}

    % Row 1
    \gridimg{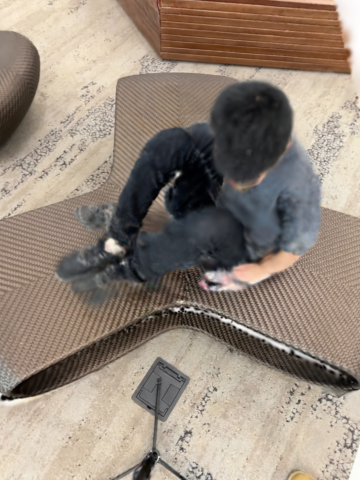}\hfill
    \gridimg{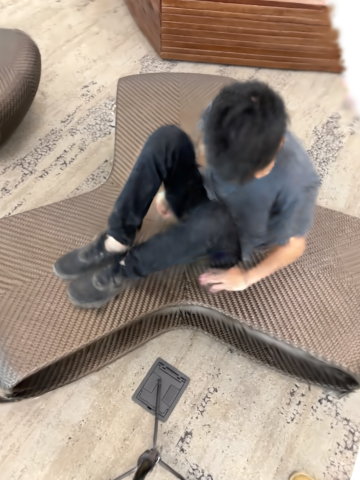}\hfill
    \gridimg{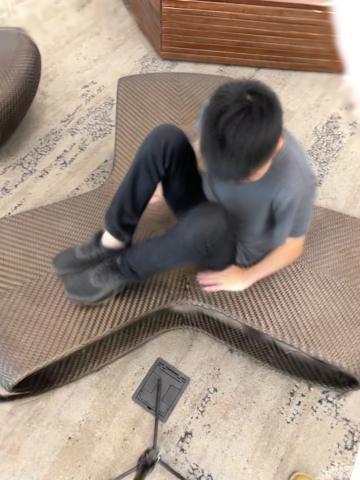}\hfill
    \gridimg{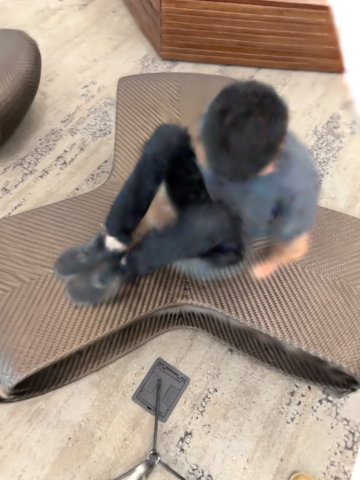}\hfill
    \gridimg{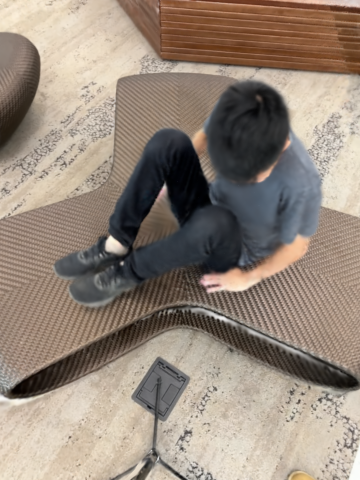}\hfill
    \gridimg{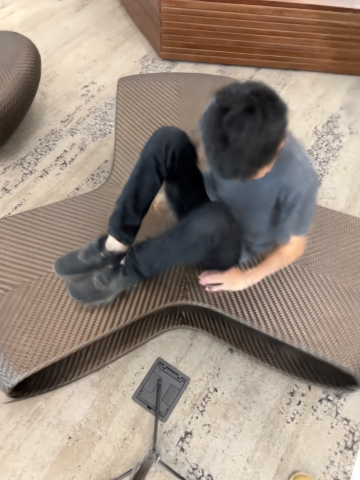}\hfill
    \gridimg{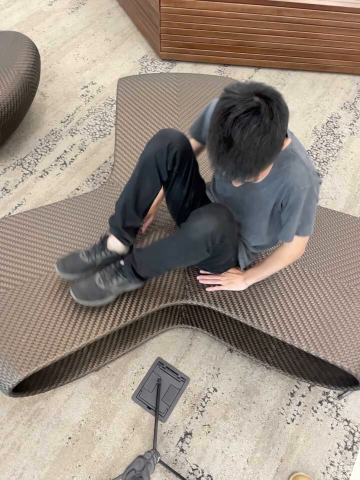}

    \vspace{2pt}

    % Row 2
    \gridimg{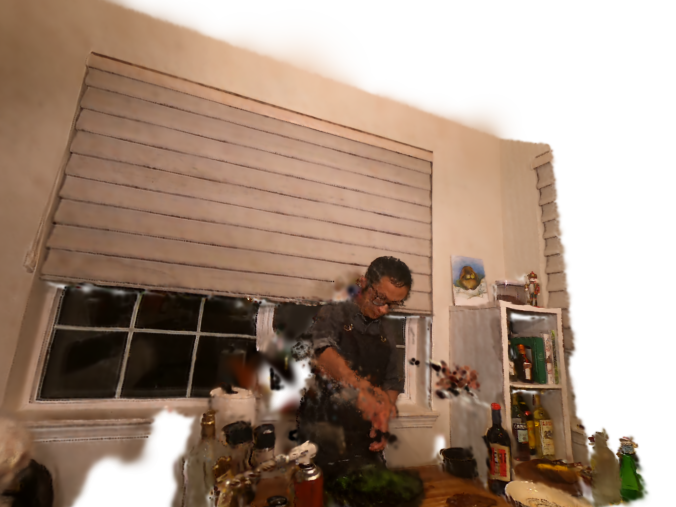}\hfill
    \gridimg{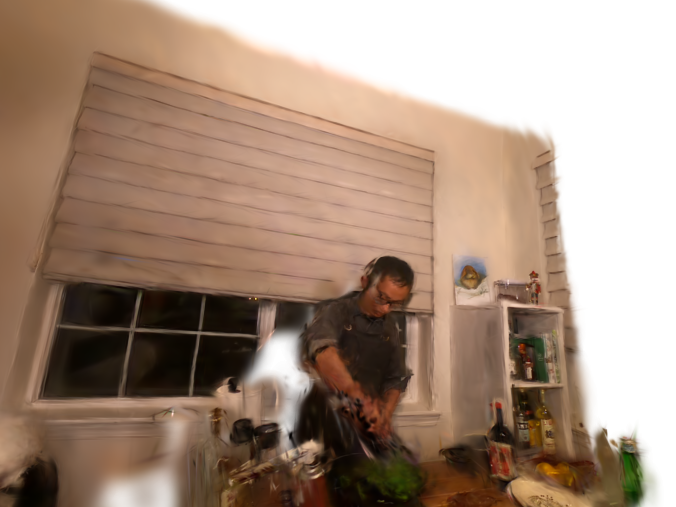}\hfill
    \gridimg{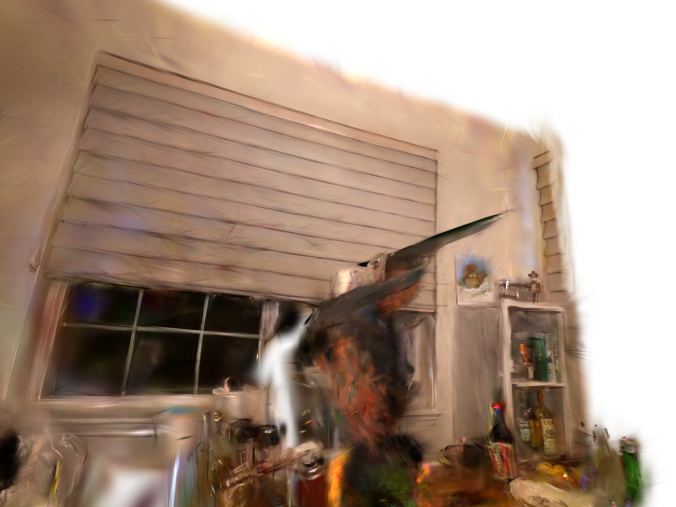}\hfill
    \gridimg{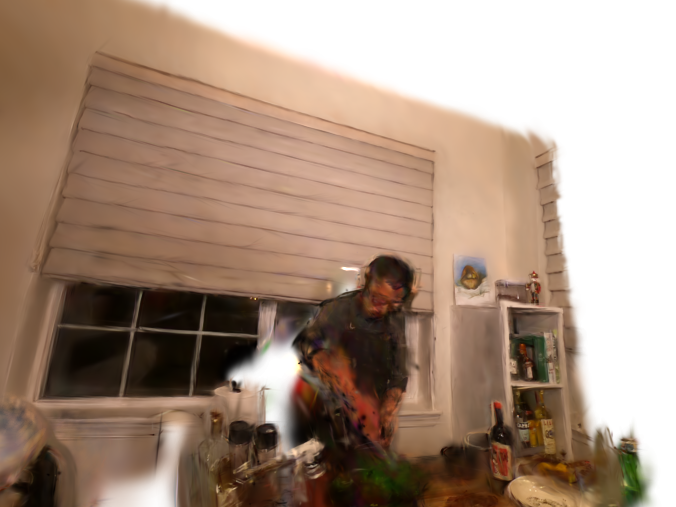}\hfill
    \gridimg{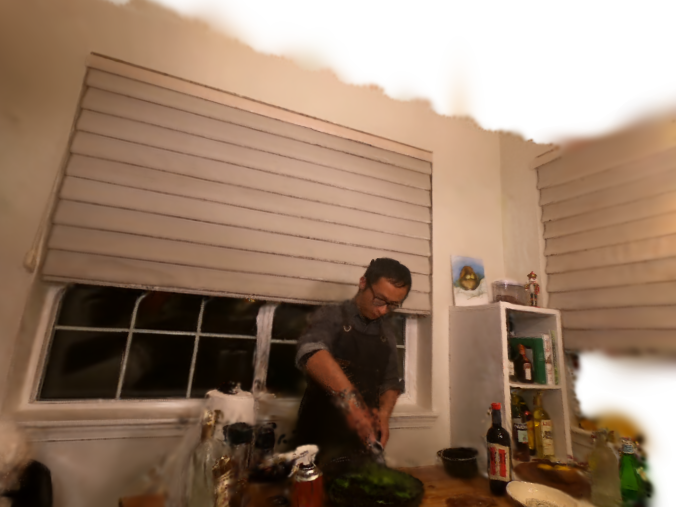}\hfill
    \gridimg{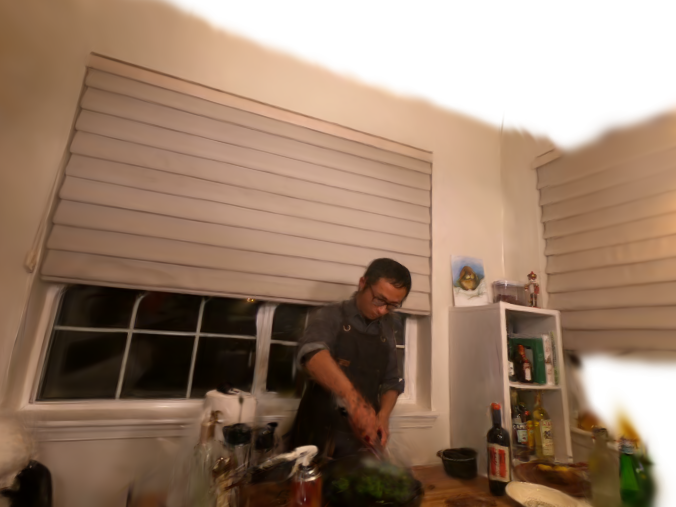}\hfill
    \gridimg{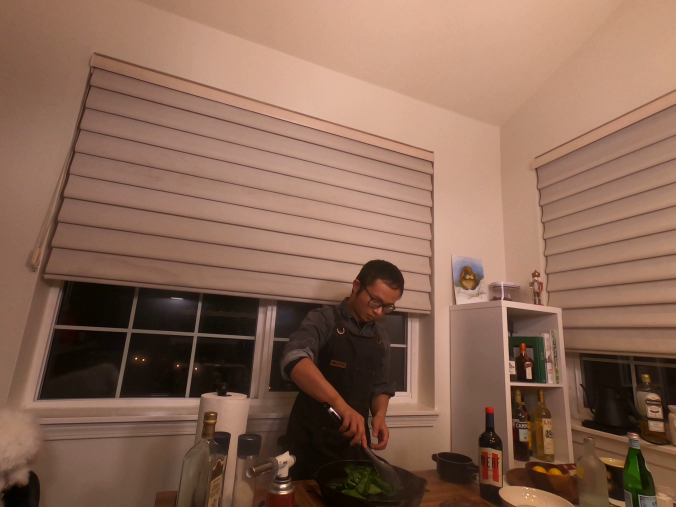}

    \vspace{2pt}

    % Row 3
    \gridimg{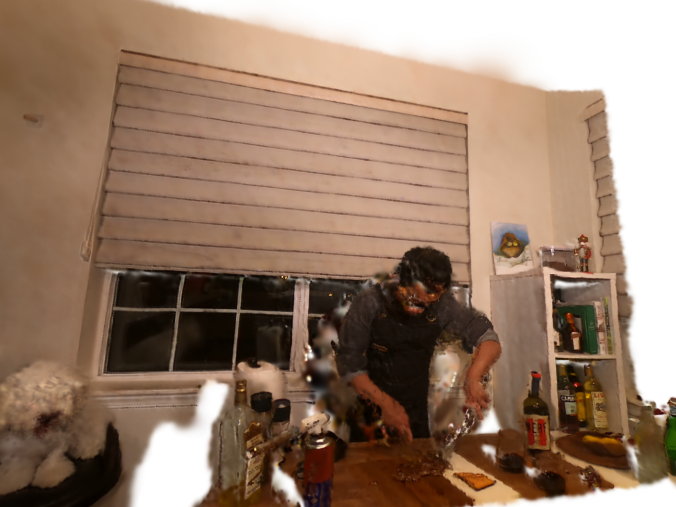}\hfill
    \gridimg{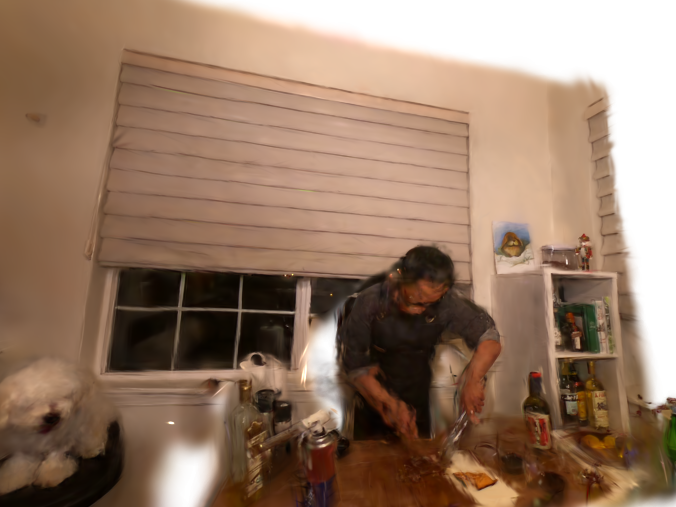}\hfill
    \gridimg{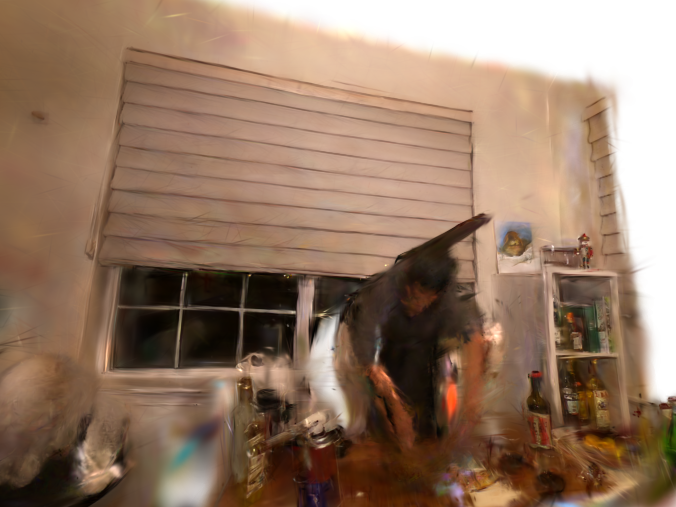}\hfill
    \gridimg{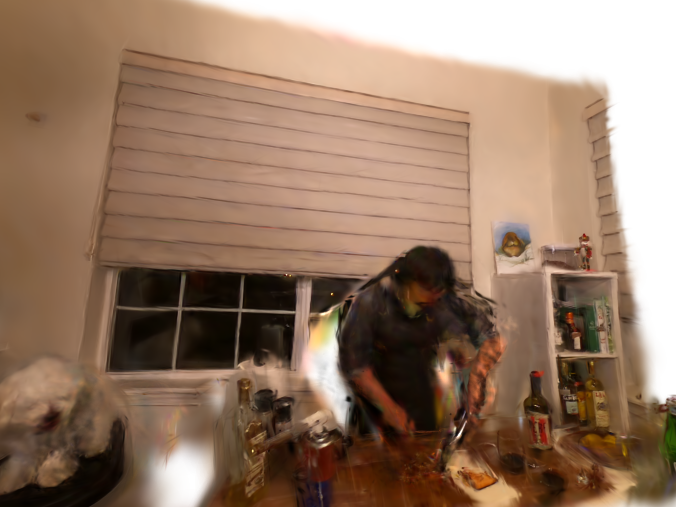}\hfill
    \gridimg{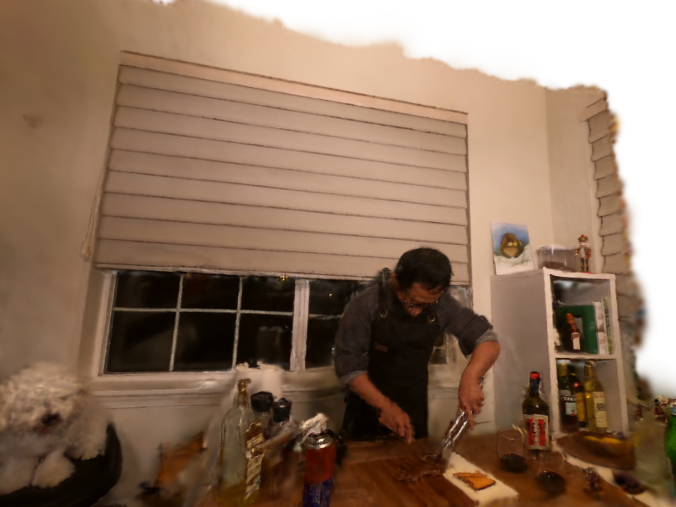}\hfill
    \gridimg{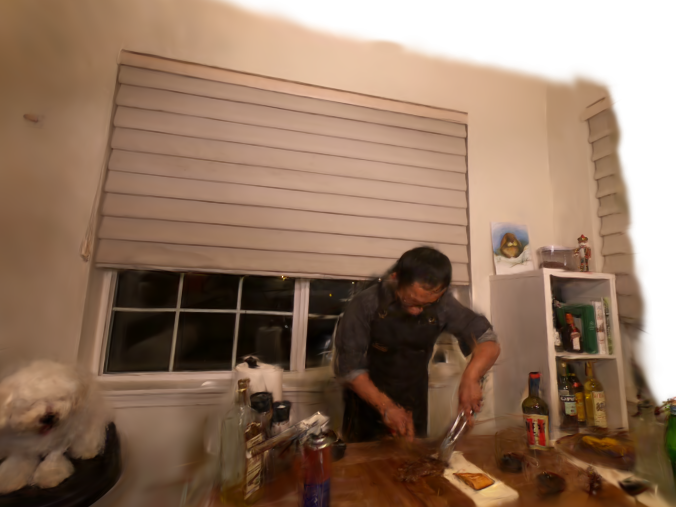}\hfill
    \gridimg{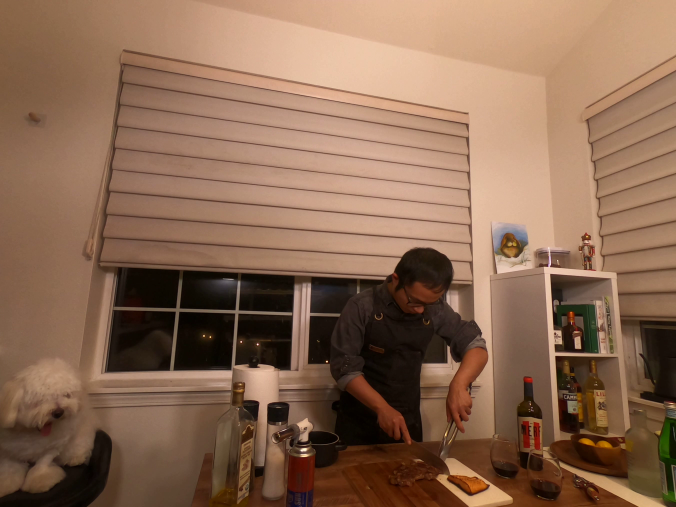}

    % roll4
    \vspace{2pt}
    \gridimg{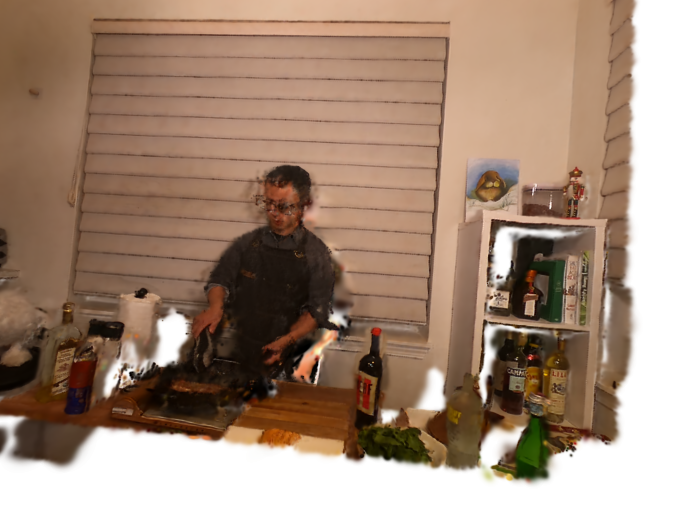}\hfill
    \gridimg{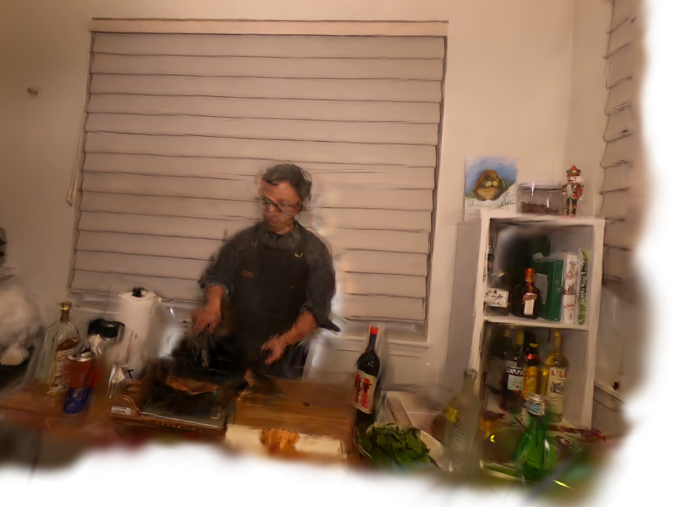}\hfill
    \gridimg{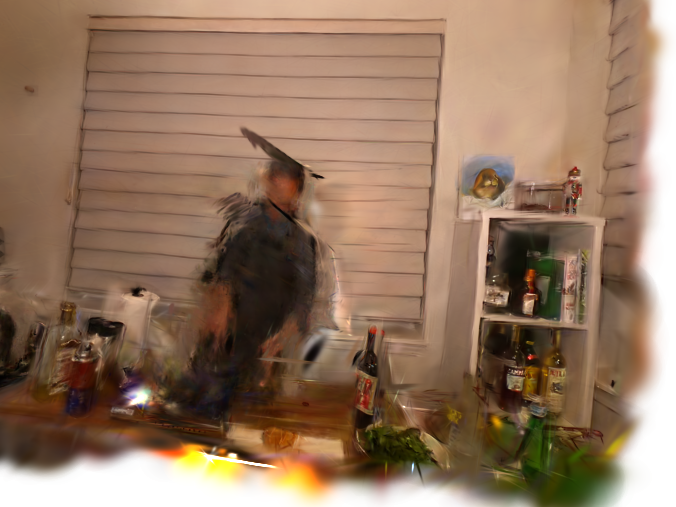}\hfill
    \gridimg{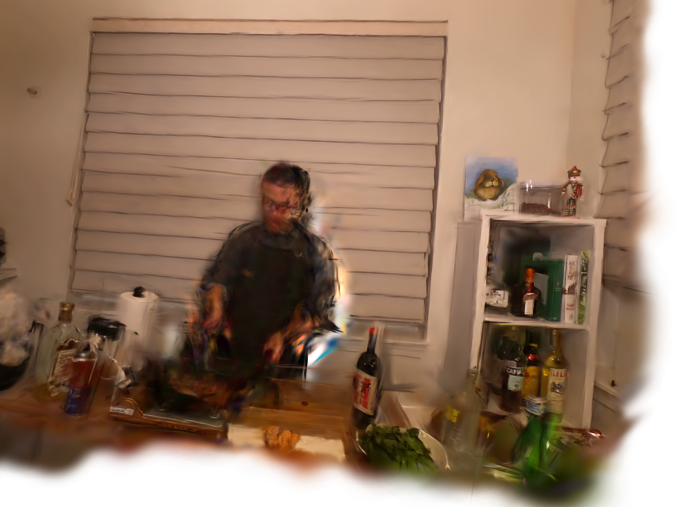}\hfill
    \gridimg{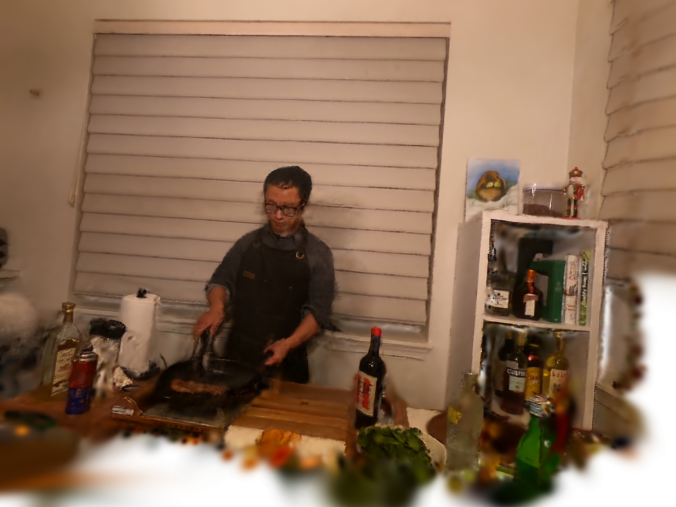}\hfill
    \gridimg{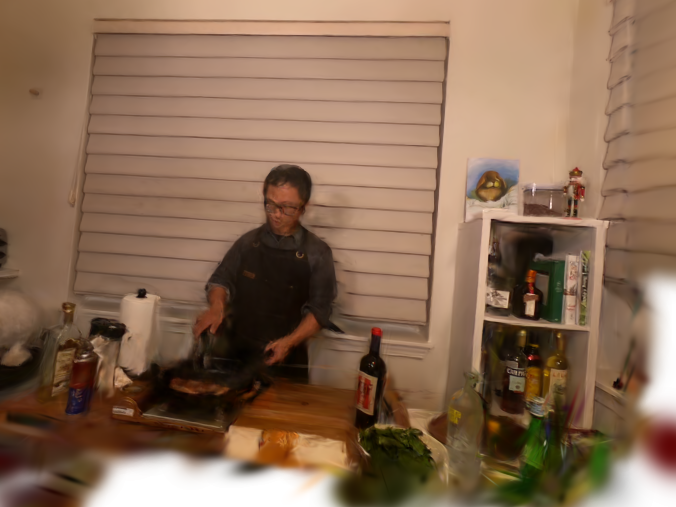}\hfill
    \gridimg{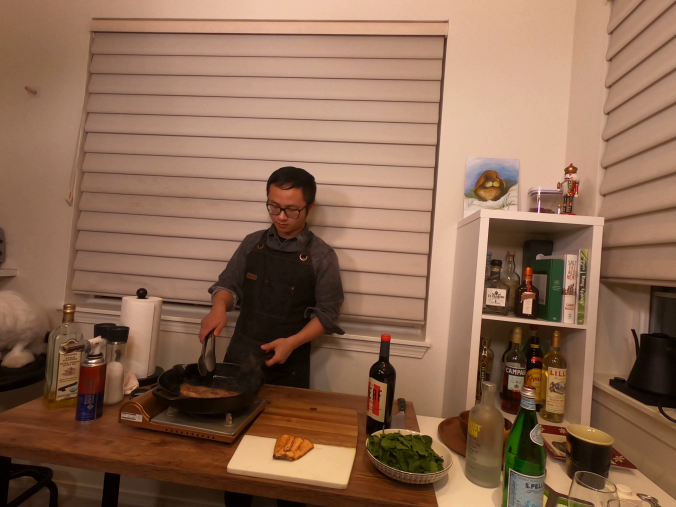}

    \caption{
        \textbf{Qualitative comparison of novel-view synthesis.}
We compare our method with HiMoR, MoSca, VIDAR, and SesplineGS.
Using either HiMoR or MoSca as the reconstruction backbone, our
method produces more complete reconstructions and reduces visible
artifacts in challenging novel views. GT denotes the corresponding
ground-truth images.
    }
    \label{fig:qualitative_comparison}
\end{figure*}

\section{Experiments}

\label{sec:exp}
% himor
% vista4d
% wan4world
% mosca
% sesplinegs
\begin{table*}[t]
\centering
\caption{\textbf{Quantitative comparison on DyCheck.}
We compare our method with monocular dynamic reconstruction baselines
using full-image and covisible-region metrics. V4D and M4D denote
Vista4D and Manifold4D, respectively. Our framework improves full-image
PSNR with both HiMoR and MoSca backbones and both generators. The best
and second-best results are shown in bold and underlined, respectively.
Asterisk $*$ indicates that the result of increased weight of photometric loss compare to the original MoSca setting.}
\label{tab:iphone_4dgs}
\setlength{\tabcolsep}{3pt}
\resizebox{\textwidth}{!}{%
\begin{tabular}{l ccccc ccccc}
\toprule
& \multicolumn{5}{c}{Full}
& \multicolumn{5}{c}{Covisible} \\
\cmidrule(lr){2-6} \cmidrule(lr){7-11}
Method
& PSNR $\uparrow$ & SSIM $\uparrow$ & LPIPS $\downarrow$
& CLIP-I $\uparrow$ & CLIP-T $\uparrow$
& mPSNR $\uparrow$ & mSSIM $\uparrow$ & mLPIPS $\downarrow$
& mCLIP-I $\uparrow$ & mCLIP-T $\uparrow$ \\
\midrule
SoM~\cite{wang2025shape}
& 17.04 & 0.506 & 0.338 & 0.8500 & 0.9724
& 18.30 & 0.655 & 0.251 & 0.9123 & 0.9765 \\

HiMoR~\cite{himor}
& 16.60 & 0.541 & \underline{0.290} & 0.8787 & 0.9806
& 18.35 & 0.686 & \underline{0.202} & 0.9275 & 0.9809 \\

MoSca~\cite{lei2025mosca}
& 16.93 & 0.579 & 0.354 & 0.8826 & 0.9792
& 19.22 & 0.716 & 0.261 & 0.9210 & 0.9811 \\

VIDAR~\cite{nazarczuk2026vidar}
& 16.91 & 0.573 & 0.321 & 0.8893 & \textbf{0.9809}
& 19.13 & 0.716 & 0.228 & 0.9252 & 0.9818 \\

SespineGS~\cite{zhang2026sespline}
& 16.77 & 0.566 & 0.395 & 0.8707 & \underline{0.9808}
& 19.10 & 0.704 & 0.305 & 0.9073 & \textbf{0.9820} \\
\midrule
HiMoR + V4D + Ours
& 17.23 & 0.504 & 0.326 & 0.8897 & 0.9804
& 18.32 & 0.655 & 0.239 & \underline{0.9321} & \underline{0.9819} \\

HiMoR + M4D + Ours
& 17.58 & 0.540 & \textbf{0.279} & \underline{0.8957} & 0.9806
& 18.87 & 0.683 & \textbf{0.196} & \textbf{0.9367} & 0.9816 \\

MoSca + V4D + Ours
& 17.85 & 0.579 & 0.365 & 0.8803 & 0.9797
& \underline{19.48} & 0.712 & 0.276 & 0.9195 & 0.9818 \\

MoSca + M4D + Ours
& \underline{17.87} & \underline{0.587} & 0.356 & 0.8894 & \underline{0.9808}
& \textbf{19.63} & \underline{0.720} & 0.268 & 0.9226 & \underline{0.9819} \\

MoSca + M4D + Ours $*$
& \textbf{18.10} & \textbf{0.590} & 0.318 & \textbf{0.8981} & 0.9775
& \textbf{19.63} & \textbf{0.724} & 0.231 & 0.9308 & 0.9794 \\
\bottomrule
\end{tabular}%
}
\end{table*}
\begin{table}[t]
    \centering
    \caption{Comparison against generative methods on DyCheck.}
    \label{tab:generative_comparison}
    \begin{tabular}{lccc}
        \toprule
        Method & mPSNR $\uparrow$ & mSSIM $\uparrow$ & mLPIPS $\downarrow$ \\
        \midrule
        TrajCrafter\cite{YuTrajectoryCrafter} &16.41 &0.448 &0.349 \\
        GEN3C \cite{ren2025gen3c}            &15.87 &0.412 &0.310 \\
        Vista4D \cite{lin2026vista4d}          &16.30 &0.400 &0.260 \\
        Manifold4D \cite{mao2026manifold4d}      &16.65 &0.389 &0.239 \\
        Ours(MoSca)  &19.55 &0.703 &0.286\\
        \midrule
        CAT4D\cite{Wu_2025cat4d}  &18.24 &0.666 &0.227 \\
        Ours + HiMor  &18.87 &0.683 &\textbf{0.196} \\
        Ours + MoSca  &\textbf{19.63} &\textbf{0.720} &0.268 \\
        \bottomrule
    \end{tabular}
\end{table}
% Requires: \usepackage{booktabs}

\begin{table}[t]
    \centering
    \caption{Quantitative results on N3DV, the video generation model we use here is Manifold4D. We additionally implement Sparsecam4D\cite{pan2026sparsecam4d} in monocular setting with our generated frames.}
    \label{tab:n3dv_results}
    \begin{tabular}{lccc}
        \toprule
        Method & mPSNR $\uparrow$ & mSSIM $\uparrow$ & mLPIPS $\downarrow$ \\
        \midrule
        SoM            &15.49	&0.645	&0.243 \\
        HiMor          &15.41	&0.646	&0.260 \\
        MoSca        &18.37	&0.713	&0.246 \\
        VIDAR            &17.33	&0.617	 &0.313 \\
        SespineGS          &18.17	&0.709	&0.255 \\
        SparseCam4D   &18.42	&0.640	&0.270 \\
        Ours + HiMor  &19.36	&0.672	&0.225 \\
        Ours + MoSca  &\textbf{20.34}	&\textbf{0.719}	&\textbf{0.208} \\
        \bottomrule
    \end{tabular}
\end{table}
\subsection{Overview}
\paragraph{Baselines.}
We compare our method with two categories of approaches.
The first consists of monocular dynamic reconstruction methods based on
Gaussian Splatting, including Shape of Motion, HiMoR, MoSca, ViDAR and SesplineGS~\cite{wang2025shape,himor,lei2025mosca,nazarczuk2026vidar,zhang2026sespline}.
The second consists of generative approaches for novel-view video synthesis
or 4D reconstruction, including TrajectoryCrafter, GEN3C, Vista4D,
Manifold4D, and CAT4D~\cite{YuTrajectoryCrafter,ren2025gen3c,lin2026vista4d,mao2026manifold4d,Wu_2025cat4d}.
% TODO: Specify any adaptations needed to compare video-generation methods
% with reconstruction methods under the same evaluation protocol.

\paragraph{Evaluation datasets.}
We evaluate our method on two real-world dynamic scene datasets.
For DyCheck~\cite{gao2022monocular}, we use the iPhone sequences with
multi-camera validation, where a handheld moving camera captures the input
video and two stationary cameras provide synchronized novel-view
observations. We use the same seven scenes as~\cite{wang2025shape} and
perform training and evaluation at a resolution of $480\times360$.
Since the provided poses of the test cameras are not sufficiently accurate,
we refine a single 6-DoF pose for each test camera before evaluation.
Unlike MoSca~\cite{lei2025mosca}, which optimizes the test pose
independently for every frame, we share one pose across all frames, as the
test cameras are stationary. The same procedure is applied to all baselines
for a fair comparison.
We also evaluate on Neural 3D Video (N3DV)~\cite{li2022n3dv}, which contains
dynamic scenes captured by 18--21 synchronized cameras surrounding the
subject. We use the four most widely used scenes, \textit{cook\_spinach},
\textit{cut\_roasted\_beef}, \textit{flame\_steak}, and
\textit{sear\_steak}.
To keep the monocular setting, we train on the central camera
\texttt{cam00} and evaluate on the four cameras farthest from it, which
assesses novel-view synthesis under large viewpoint changes. We use the
first 81 frames of each scene at a resolution of $676\times507$.
As N3DV does not provide covisibility masks, we compute them ourselves and
describe the procedure in the supplementary material.

\paragraph{Evaluation metrics.}
We evaluate novel-view renderings against the corresponding
ground-truth images using PSNR, SSIM, and LPIPS to measure pixel-level
and perceptual similarity.
We additionally report CLIP-I and CLIP-T to assess image-level
and text-image semantic similarity, respectively.
Following the co-visibility evaluation protocol of
DyCheck~\cite{gao2022monocular}, we report both full-image metrics and
their masked counterparts (mPSNR, mSSIM, mLPIPS, mCLIP-I, and mCLIP-T),
where the prefix ``m'' denotes evaluation on co-visible regions.
%Apple”, “Block”, “Paper-windmill”, “Teddy”, "spin","wheel","space-out"

\paragraph{Implementation details.}
For a fair comparison, we use the same per-frame camera parameters
and depth maps, estimated by VGGT-Omega~\cite{vggt-omega}, to train
all reconstruction baselines and our method. For motion tracking,
Shape of Motion and HiMoR use the same 3D tracks, obtained with
TAPIP3D~\cite{zhang2026tapip3d} and VGGT-Omega depth. MoSca, ViDAR,
and SesplineGS obtain their tracks using the same tracking pipeline.

We evaluate our method with two Dynamic Gaussian Splatting backbones,
HiMoR~\cite{himor} and MoSca~\cite{lei2025mosca}. For HiMoR, we
estimate dynamic masks with GMOS~\cite{xie2026gmos} and use tracks
within the masks to initialize the dynamic Gaussians. We follow the
original training schedules of the two backbones, training HiMoR for
500 epochs and MoSca for 8,000 steps.

\subsection{Comparison with Baselines}
\begin{figure*}[t]
    \centering
    \newcommand{\ablcol}[2]{%
        \begin{minipage}[t]{0.13\linewidth}
            \centering
            {\small #1}\par\vspace{1pt}
            \includegraphics[width=\linewidth]{fig/1_00146abl/#2}
        \end{minipage}}
    \ablcol{Furthest}{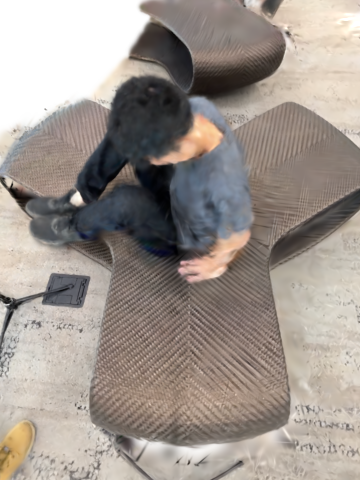}\hspace{2pt}%
    \ablcol{Independent}{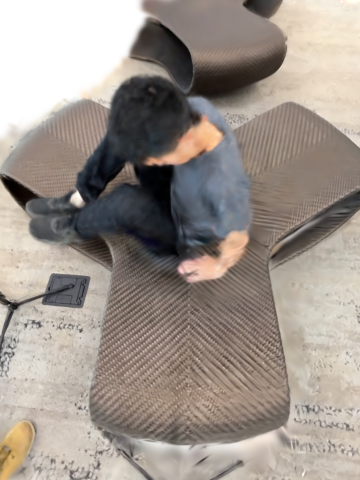}\hspace{2pt}%
    \ablcol{No filter}{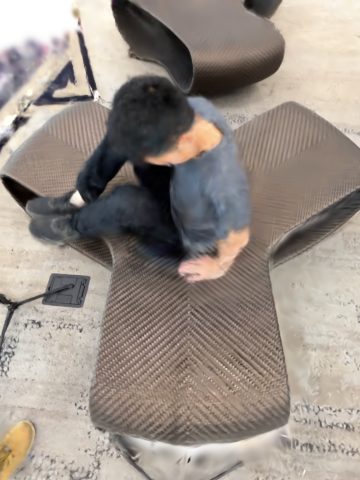}\hspace{2pt}%
    \ablcol{No absorption}{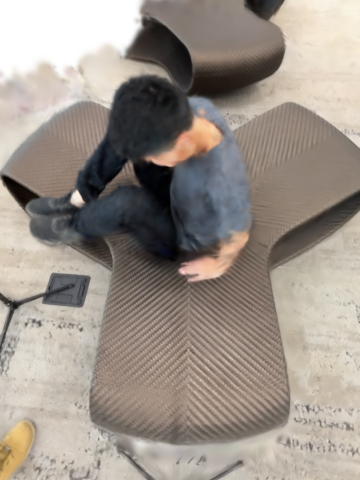}\hspace{2pt}%
    \ablcol{Ours}{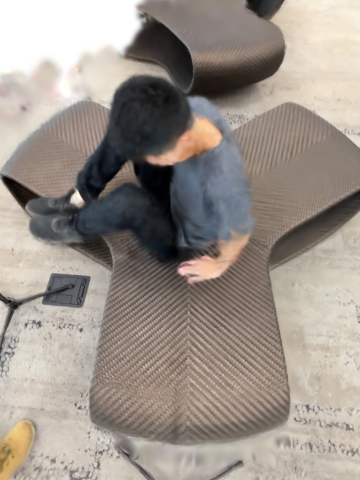}\hspace{2pt}%
    \ablcol{GT}{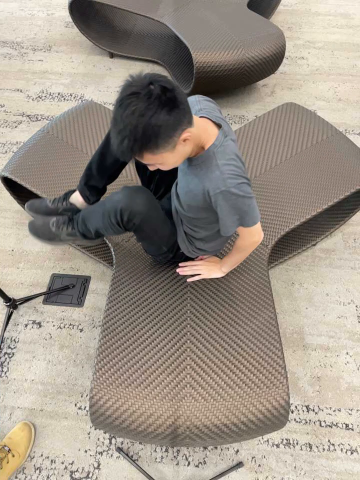}
    \caption{Qualitative ablation on DyCheck. Evaluate on Mosca + Ours + M4D. }
    \label{fig:abl_qual}
\end{figure*}
\label{sec:comp}

\paragraph{Comparison on DyCheck benchmark.}
Tab.~\ref{tab:iphone_4dgs} compares our method with monocular 4D Gaussian
Splatting methods, including SoM~\cite{wang2025shape},
HiMoR~\cite{himor}, MoSca~\cite{lei2025mosca},
ViDAR~\cite{nazarczuk2026vidar}, and SesplineGS~\cite{zhang2026sespline}.
Our framework consistently improves both backbones.
With Manifold4D, it raises the full-image PSNR of MoSca from 16.93 to
17.87 and that of HiMoR from 16.60 to 17.58, achieving the best PSNR
among all methods. The gains on full images are larger than those on
covisible regions (e.g., 19.22 to 19.63 mPSNR for MoSca), as the generated
views mainly supplement regions that are not observed in the input video.
The improvement also holds in semantic similarity: our method raises
CLIP-I of HiMoR from 0.879 to 0.896 and mCLIP-I from 0.928 to 0.937.
Manifold4D yields better results than Vista4D on both backbones,
while both generators improve PSNR over the corresponding backbone,
indicating that our framework benefits from a stronger generator but
is not tied to a specific one.

We further compare our method with generative approaches in
Tab.~\ref{tab:generative_comparison}.
TrajectoryCrafter~\cite{YuTrajectoryCrafter},
GEN3C~\cite{ren2025gen3c}, Vista4D~\cite{lin2026vista4d}, and
Manifold4D~\cite{mao2026manifold4d} directly re-render the input video
along the test camera trajectory, whereas CAT4D~\cite{Wu_2025cat4d}
generates multi-view videos and reconstructs a 4D representation from
them.

For a fair comparison, we evaluate the first four methods and our
MoSca-based method at a resolution of $384 \times 672$ and a clip length
of 49 frames. We also compare CAT4D with our Himor- and MoSca-based
methods under the $2\times$ setting. All metrics are evaluated on
covisible regions. At $384 \times 672$, our method achieves higher
mPSNR and mSSIM than all four generative baselines. Under the $2\times$
setting, both of our variants outperform CAT4D in mPSNR and mSSIM,
while our Himor-based variant also achieves a lower mLPIPS.

\paragraph{Comparison on N3DV benchmark.}
Tab.~\ref{tab:n3dv_results} reports results on N3DV,
where we evaluate on the four cameras farthest from the input camera.
Under these large viewpoint changes, our framework improves MoSca
from 18.37 to 20.34 mPSNR and HiMoR from 15.41 to 19.36 mPSNR,
and reduces mLPIPS from 0.246 to 0.208 and from 0.260 to 0.225, respectively.
Ours + MoSca achieves the performance among all methods.
The gains are larger than on DyCheck,
since the test views deviate further from the input trajectory
and rely more on the generated observations.
As shown in Fig.~\ref{fig:qualitative_comparison},
MoSca produces over-smoothed renderings in regions the input never observed,
whereas ours recovers sharper details from the generated views. Moreover, our method faithfully completes missing content inside the scene, such as regions occluded by the dynamic subject in the input video, which the baselines leave as holes or blurry artifacts.

\subsection{Ablation Study}
\label{sec:abl}
Unless otherwise specified, ablations use MoSca with Manifold4D.

\paragraph{Ablation of virtual camera placement.}
\begin{table}[t]
    \centering
    \small
    \setlength{\tabcolsep}{5pt}
    \caption{Ablation of virtual camera placement on DyCheck.}
    \label{tab:abs_camera_place}
    \begin{tabular}{lccc}
        \toprule
        Placement & mPSNR$\uparrow$ & mSSIM$\uparrow$ & mLPIPS$\downarrow$ \\
        \midrule
        Furthest~\cite{Wu_2025cat4d} & 19.37 & 0.707 & 0.280 \\
        Ours                         & \textbf{19.63} & \textbf{0.720} & \textbf{0.268} \\
        \bottomrule
    \end{tabular}
\end{table}
In Tab.~\ref{tab:abs_camera_place}, we compare our placement strategy
(Sec.~\ref{sec:place}) with the strategy of CAT4D~\cite{Wu_2025cat4d} (Furthest),
which selects $K$ viewpoints from the input camera poses by farthest point sampling
and generates a video at each fixed viewpoint across all timestamps.
Our placement achieves better results on all metrics
(19.63 vs.\ 19.37 mPSNR, 0.268 vs.\ 0.280 mLPIPS).
Since the Furthest cameras stay fixed while the source camera moves,
they are often far from the source view at a given timestamp.
This leaves large holes in the conditioning renders,
so the generator has to hallucinate more content.
They are also restricted to viewpoints the input camera has already visited.
In contrast, our virtual cameras follow the source trajectory
with a bounded angular offset.
This keeps the conditioning reliable at every timestamp
while also providing views that the input never covered.

\paragraph{Ablation of virtual camera numbers.}
\begin{table}[t]
    \centering
    \small
    \setlength{\tabcolsep}{4pt}
    \caption{Ablation of the number of virtual cameras on N3DV.}
    \label{tab:abs_camera_num}
    \begin{tabular}{lccccc}
        \toprule
        \#Cameras & 0 & 1 & 2 & 4 & 6 \\
        \midrule
        mPSNR$\uparrow$ & 18.37 & 19.31 & 19.71 & 19.98 & \textbf{20.34} \\
        \bottomrule
    \end{tabular}
\end{table}
Tab.~\ref{tab:abs_camera_num} varies the number of virtual cameras on N3DV.
Adding a single virtual camera already improves mPSNR from 18.37 to
19.31, and the performance increases steadily to 20.34 with six cameras.
The gain diminishes as more cameras are added, as later views
increasingly overlap with regions already covered by the point cloud.
We use six cameras by default.

\paragraph{Ablation of components.}
% Requires: \usepackage{booktabs}
\begin{table}[t]
    \centering
    \small
    \setlength{\tabcolsep}{5pt}
    \caption{Ablation of components on DyCheck (MoSca + Manifold4D).}
    \label{tab:abs_opt}
    \begin{tabular}{lccc}
        \toprule
        Variant & mPSNR$\uparrow$ & mSSIM$\uparrow$ & mLPIPS$\downarrow$ \\
        \midrule
        Independent   & 19.41 & 0.705 & 0.300 \\
        No filter     & 19.37 & 0.709 & 0.271 \\
        No absorption & 19.19 & 0.701 & 0.304 \\
        Ours          & \textbf{19.63} & \textbf{0.720} & \textbf{0.268} \\
        \bottomrule
    \end{tabular}
\end{table}

        %No pose opt. &19.58	&0.718	&0.273 \\
As shown in Fig.~\ref{fig:abl_qual} and Tab.~\ref{tab:abs_opt}, we ablate the key components of our framework.
Generating each virtual view separately instead of merging views sequentially
(Independent) degrades performance, especially in mLPIPS.
This shows that conditioning on the progressively expanded point cloud
is necessary to keep the generated views consistent with each other.
Merging all newly revealed pixels without filter (No filter) lowers mPSNR to 19.37.
Without the confidence and view-agreement criterion, pixels with unreliable geometry
are lifted into the point cloud and propagate errors to later generation steps.
Finally, removing the per-Gaussian inconsistency absorption (No Absorption) causes the largest drop
(19.19 mPSNR), even falling slightly below the MoSca baseline
(19.22 in Tab.~\ref{tab:iphone_4dgs}).
This suggests that directly fitting generated views corrupts the observed regions,
and the inconsistency absorption mechanism prevents this.
\section{Conclusion}
\label{sec:conclusion}
We presented Truth from Dreams, a framework that incorporates camera-controlled video generation into monocular dynamic Gaussian Splatting. Virtual trajectories rotated around the dynamic subject balance viewpoint coverage against generation reliability, and consistent merging maintains a shared 4D point cloud that admits only reliable generated content. Inconsistency absorption further lets the reconstruction fit generated views while preserving the observed appearance. Our framework generalizes across backbones and generators, improving reconstruction on DyCheck and N3DV, especially under large viewpoint deviations.
% \section{Conclusion}
% \label{sec:conclusion}
% We presented Truth from Dreams, a framework that incorporates camera-controlled video generation into monocular dynamic Gaussian Splatting. Virtual trajectories are rotated around the dynamic subject under bounded angular deviations, balancing viewpoint coverage against generation reliability. Novel-view videos are then generated sequentially through consistent merging, where a shared 4D point cloud anchored to the input observations conditions each step and admits only reliable generated content. During reconstruction, inconsistency absorption assigns each Gaussian a learnable real-view visibility, fitting the generated views while preserving the observed appearance. Our framework works with different backbones and video generators, and improves reconstruction quality on DyCheck and N3DV, especially under large viewpoint deviations.

% CVPR 2027 requires a disclosure after the main text and before references.
\section*{LLM Usage Statement}
Claude (Anthropic) assisted with literature discovery, organization of the
manuscript, drafting and editing prose, notation, writing experiment scripts, and LaTeX table formatting. The authors supplied the experimental measurements and remain responsible for all technical claims, citations, analyses, and the final manuscript.

\section*{Acknowledgments}
The author Zijia Dai would like to thank the fund support from Natural Science Foundation of China(W2531052). 

{
    \small
    \bibliographystyle{ieeenat_fullname}
    \bibliography{main}

@String(CVPR= {IEEE Conf. Comput. Vis. Pattern Recog.})

@String(ICCV= {Int. Conf. Comput. Vis.})

@String(CVPR  = {CVPR})

@String(ICCV  = {ICCV})

@inproceedings{wang2025shape,
  title={Shape of motion: 4d reconstruction from a single video},
  author={Wang, Qianqian and Ye, Vickie and Gao, Hang and Zeng, Weijia and Austin, Jake and Li, Zhengqi and Kanazawa, Angjoo},
  booktitle={2025 IEEE/CVF International Conference on Computer Vision (ICCV)},
  pages={9660--9672},
  year={2025},
  organization={IEEE}
}

@inproceedings{lei2025mosca,
  title={Mosca: Dynamic gaussian fusion from casual videos via 4d motion scaffolds},
  author={Lei, Jiahui and Weng, Yijia and Harley, Adam W and Guibas, Leonidas and Daniilidis, Kostas},
  booktitle={2025 IEEE/CVF Conference on Computer Vision and Pattern Recognition (CVPR)},
  pages={6165--6177},
  year={2025},
  organization={IEEE}
}

@inproceedings{wu2025difix3d+,
  title={Difix3d+: Improving 3d reconstructions with single-step diffusion models},
  author={Wu, Jay Zhangjie and Zhang, Yuxuan and Turki, Haithem and Ren, Xuanchi and Gao, Jun and Shou, Mike Zheng and Fidler, Sanja and Gojcic, Zan and Ling, Huan},
  booktitle={2025 IEEE/CVF Conference on Computer Vision and Pattern Recognition (CVPR)},
  pages={26024--26035},
  year={2025},
  organization={IEEE}
}

@article{yu2024viewcrafter,
  title={Viewcrafter: Taming video diffusion models for high-fidelity novel view synthesis},
  author={Yu, Wangbo and Xing, Jinbo and Yuan, Li and Hu, Wenbo and Li, Xiaoyu and Huang, Zhipeng and Gao, Xiangjun and Wong, Tien-Tsin and Shan, Ying and Tian, Yonghong},
  journal={arXiv preprint arXiv:2409.02048},
  year={2024}
}

@article{gao2024cat3d,
  title={Cat3d: Create anything in 3d with multi-view diffusion models},
  author={Gao, Ruiqi and Holynski, Aleksander and Henzler, Philipp and Brussee, Arthur and Martin-Brualla, Ricardo and Srinivasan, Pratul and Barron, Jonathan T and Poole, Ben},
  journal={arXiv preprint arXiv:2405.10314},
  year={2024}
}

@inproceedings{joo2015panoptic,
  title={Panoptic studio: A massively multiview system for social motion capture},
  author={Joo, Hanbyul and Liu, Hao and Tan, Lei and Gui, Lin and Nabbe, Bart and Matthews, Iain and Kanade, Takeo and Nobuhara, Shohei and Sheikh, Yaser},
  booktitle={Proceedings of the IEEE international conference on computer vision},
  pages={3334--3342},
  year={2015}
}

@inproceedings{li2022n3dv,
  title={Neural 3d video synthesis from multi-view video},
  author={Li, Tianye and Slavcheva, Mira and Zollhoefer, Michael and Green, Simon and Lassner, Christoph and Kim, Changil and Schmidt, Tanner and Lovegrove, Steven and Goesele, Michael and Newcombe, Richard and others},
  booktitle={2022 IEEE/CVF Conference on Computer Vision and Pattern Recognition (CVPR)},
  pages={5511--5521},
  year={2022},
  organization={IEEE}
}

@InProceedings{Wu_2025cat4d,
    author    = {Wu, Rundi and Gao, Ruiqi and Poole, Ben and Trevithick, Alex and Zheng, Changxi and Barron, Jonathan T. and Holynski, Aleksander},
    title     = {CAT4D: Create Anything in 4D with Multi-View Video Diffusion Models},
    booktitle = {Proceedings of the IEEE/CVF Conference on Computer Vision and Pattern Recognition (CVPR)},
    month     = {June},
    year      = {2025},
    pages     = {26057-26068}
}

@inproceedings{dai2026fasteventdgs,
  title={FastEventDGS: Deformable Gaussian Splatting for Fast Dynamic Scenes from a Single Event Camera},
  author={Dai, Zijia and Messikommer, Nico and Zou, Rong and Zubic, Nikola and Scaramuzza, Davide and Kneip, Laurent},
  booktitle={Proceedings of the IEEE/CVF Conference on Computer Vision and Pattern Recognition},
  pages={29537--29546},
  year={2026}
}

@inproceedings{pan2026sparsecam4d,
  title={SparseCam4D: Spatio-Temporally Consistent 4D Reconstruction from Sparse Cameras},
  author={Pan, Weihong and Zhang, Xiaoyu and Zhang, Zhuang and Ye, Zhichao and Wang, Nan and Liu, Haomin and Zhang, Guofeng},
  booktitle={Proceedings of the IEEE/CVF Conference on Computer Vision and Pattern Recognition},
  pages={33237--33247},
  year={2026}
}

@inproceedings{pumarola2020d,
  title={{D-NeRF: Neural Radiance Fields for Dynamic Scenes}},
  author={Pumarola, Albert and Corona, Enric and Pons-Moll, Gerard and Moreno-Noguer, Francesc},
  booktitle={Proceedings of the IEEE/CVF Conference on Computer Vision and Pattern Recognition},
  year={2021}
}

@article{park2021hypernerf,
  author = {Park, Keunhong and Sinha, Utkarsh and Hedman, Peter and Barron, Jonathan T. and Bouaziz, Sofien and Goldman, Dan B and Martin-Brualla, Ricardo and Seitz, Steven M.},
  title = {HyperNeRF: A Higher-Dimensional Representation for Topologically Varying Neural Radiance Fields},
  journal = {ACM Trans. Graph.},
  issue_date = {December 2021},
  publisher = {ACM},
  volume = {40},
  number = {6},
  month = {dec},
  year = {2021},
  articleno = {238},
}

@inproceedings{park2021nerfies,
  title={Nerfies: Deformable neural radiance fields},
  author={Park, Keunhong and Sinha, Utkarsh and Barron, Jonathan T and Bouaziz, Sofien and Goldman, Dan B and Seitz, Steven M and Martin-Brualla, Ricardo},
  booktitle={2021 IEEE/CVF International Conference on Computer Vision (ICCV)},
  pages={5845--5854},
  year={2021},
  organization={IEEE}
}

@inproceedings{li2021neural,
  title={Neural scene flow fields for space-time view synthesis of dynamic scenes},
  author={Li, Zhengqi and Niklaus, Simon and Snavely, Noah and Wang, Oliver},
  booktitle={Proceedings of the IEEE/CVF conference on computer vision and pattern recognition},
  pages={6498--6508},
  year={2021}
}

@article{gao2022monocular,
  title={Monocular dynamic view synthesis: A reality check},
  author={Gao, Hang and Li, Ruilong and Tulsiani, Shubham and Russell, Bryan and Kanazawa, Angjoo},
  journal={Advances in Neural Information Processing Systems},
  volume={35},
  pages={33768--33780},
  year={2022}
}

@inproceedings{martin2021nerf,
  title={Nerf in the wild: Neural radiance fields for unconstrained photo collections},
  author={Martin-Brualla, Ricardo and Radwan, Noha and Sajjadi, Mehdi SM and Barron, Jonathan T and Dosovitskiy, Alexey and Duckworth, Daniel},
  booktitle={2021 IEEE/CVF conference on computer vision and pattern recognition (CVPR)},
  pages={7206--7215},
  year={2021},
  organization={IEEE}
}

@inproceedings{sabour2023robustnerf,
  title={Robustnerf: Ignoring distractors with robust losses},
  author={Sabour, Sara and Vora, Suhani and Duckworth, Daniel and Krasin, Ivan and Fleet, David J and Tagliasacchi, Andrea},
  booktitle={2023 IEEE/CVF Conference on Computer Vision and Pattern Recognition (CVPR)},
  pages={20626--20636},
  year={2023},
  organization={IEEE}
}

@article{sabour2025spotlesssplats,
  title={Spotlesssplats: Ignoring distractors in 3d gaussian splatting},
  author={Sabour, Sara and Goli, Lily and Kopanas, George and Matthews, Mark and Lagun, Dmitry and Guibas, Leonidas and Jacobson, Alec and Fleet, David and Tagliasacchi, Andrea},
  journal={ACM Transactions on Graphics},
  volume={44},
  number={2},
  pages={1--11},
  year={2025},
  publisher={ACM, New York, NY}
}

@article{kulhanek2024wildgaussians,
  title={Wildgaussians: 3d gaussian splatting in the wild},
  author={Kulhanek, Jonas and Peng, Songyou and Kukelova, Zuzana and Pollefeys, Marc and Sattler, Torsten},
  journal={arXiv preprint arXiv:2407.08447},
  year={2024}
}

@article{nazarczuk2026vidar,
  title={Vidar: Video diffusion-aware 4d reconstruction from monocular inputs},
  author={Nazarczuk, Michal and Catley-Chandar, Sibi and Tanay, Thomas and Zhang, Zhensong and Slabaugh, Greg and P{\'e}rez-Pellitero, Eduardo},
  journal={Advances in Neural Information Processing Systems},
  volume={38},
  pages={132090--132118},
  year={2026}
}

@inproceedings{yang2024deformable,
  title={Deformable 3d gaussians for high-fidelity monocular dynamic scene reconstruction},
  author={Yang, Ziyi and Gao, Xinyu and Zhou, Wen and Jiao, Shaohui and Zhang, Yuqing and Jin, Xiaogang},
  booktitle={2024 IEEE/CVF Conference on Computer Vision and Pattern Recognition (CVPR)},
  pages={20331--20341},
  year={2024},
  organization={IEEE}
}

@InProceedings{Wu_2024_CVPR,
    author    = {Wu, Guanjun and Yi, Taoran and Fang, Jiemin and Xie, Lingxi and Zhang, Xiaopeng and Wei, Wei and Liu, Wenyu and Tian, Qi and Wang, Xinggang},
    title     = {4D Gaussian Splatting for Real-Time Dynamic Scene Rendering},
    booktitle = {Proceedings of the IEEE/CVF Conference on Computer Vision and Pattern Recognition (CVPR)},
    month     = {June},
    year      = {2024},
    pages     = {20310-20320}
}

@inproceedings{huang2024sc,
  title={Sc-gs: Sparse-controlled gaussian splatting for editable dynamic scenes},
  author={Huang, Yi-Hua and Sun, Yang-Tian and Yang, Ziyi and Lyu, Xiaoyang and Cao, Yan-Pei and Qi, Xiaojuan},
  booktitle={2024 IEEE/CVF Conference on Computer Vision and Pattern Recognition (CVPR)},
  pages={4220--4230},
  year={2024},
  organization={IEEE}
}

@InProceedings{BaiReCamMaster,
    author    = {Bai, Jianhong and Xia, Menghan and Fu, Xiao and Wang, Xintao and Mu, Lianrui and Cao, Jinwen and Liu, Zuozhu and Hu, Haoji and Bai, Xiang and Wan, Pengfei and Zhang, Di},
    title     = {ReCamMaster: Camera-Controlled Generative Rendering from A Single Video},
    booktitle = {Proceedings of the IEEE/CVF International Conference on Computer Vision (ICCV)},
    month     = {October},
    year      = {2025},
    pages     = {14834-14844}
}

@InProceedings{YuTrajectoryCrafter,
    author    = {Yu, Mark and Hu, Wenbo and Xing, Jinbo and Shan, Ying},
    title     = {TrajectoryCrafter: Redirecting Camera Trajectory for Monocular Videos via Diffusion Models},
    booktitle = {Proceedings of the IEEE/CVF International Conference on Computer Vision (ICCV)},
    month     = {October},
    year      = {2025},
    pages     = {100-111}
}

@inproceedings{ren2025gen3c,
  title={Gen3c: 3d-informed world-consistent video generation with precise camera control},
  author={Ren, Xuanchi and Shen, Tianchang and Huang, Jiahui and Ling, Huan and Lu, Yifan and Nimier-David, Merlin and M{\"u}ller, Thomas and Keller, Alexander and Fidler, Sanja and Gao, Jun},
  booktitle={2025 IEEE/CVF Conference on Computer Vision and Pattern Recognition (CVPR)},
  pages={6121--6132},
  year={2025},
  organization={IEEE}
}

@inproceedings{huang2025vivid4d,
  title={Vivid4d: Improving 4d reconstruction from monocular video by video inpainting},
  author={Huang, Jiaxin and Miao, Sheng and Yang, Bangbang and Ma, Yuewen and Liao, Yiyi},
  booktitle={2025 IEEE/CVF International Conference on Computer Vision (ICCV)},
  pages={1--13},
  year={2025},
  organization={IEEE}
}

@article{liu2024enhancer,
  title={3dgs-enhancer: Enhancing unbounded 3d gaussian splatting with view-consistent 2d diffusion priors},
  author={Liu, Xi and Zhou, Chaoyi and Huang, Siyu},
  journal={Advances in Neural Information Processing Systems},
  volume={37},
  pages={133305--133327},
  year={2024}
}

@article{liu2026reconx,
  title={Reconx: Reconstruct any scene from sparse views with video diffusion model},
  author={Liu, Fangfu and Sun, Wenqiang and Wang, Hanyang and Wang, Yikai and Sun, Haowen and Ye, Junliang and Zhang, Jun and Duan, Yueqi},
  journal={IEEE Transactions on Image Processing},
  year={2026},
  publisher={IEEE}
}

@inproceedings{zhang2026sespline,
  title={Learning explicit continuous motion representation for dynamic gaussian splatting from monocular videos},
  author={Zhang, Xuankai and Xiao, Junjin and Huang, Shangwei and Zheng, Wei-shi and Zhang, Qing},
  booktitle={Proceedings of the IEEE/CVF Conference on Computer Vision and Pattern Recognition},
  pages={33291--33300},
  year={2026}
}

@article{simeoni2025dinov3,
  title={Dinov3},
  author={Sim{\'e}oni, Oriane and Vo, Huy V and Seitzer, Maximilian and Baldassarre, Federico and Oquab, Maxime and Jose, Cijo and Khalidov, Vasil and Szafraniec, Marc and Yi, Seungeun and Ramamonjisoa, Micha{\"e}l and others},
  journal={arXiv preprint arXiv:2508.10104},
  year={2025}
}

@inproceedings{wimmer2026anyup,
  title={Anyup: Universal feature upsampling},
  author={Wimmer, Thomas and Truong, Prune and Rakotosaona, Marie-Julie and Oechsle, Michael and Tombari, Federico and Schiele, Bernt and Lenssen, Jan Eric},
  booktitle={International Conference on Learning Representations},
  volume={2026},
  pages={140700--140720},
  year={2026}
}

@InProceedings{vggt-omega,
    author    = {Wang, Jianyuan and Chen, Minghao and Zhang, Shangzhan and Karaev, Nikita and Sch\"onberger, Johannes and Labatut, Patrick and Bojanowski, Piotr and Novotny, David and Vedaldi, Andrea and Rupprecht, Christian},
    title     = {VGGT-Omega},
    booktitle = {Proceedings of the IEEE/CVF Conference on Computer Vision and Pattern Recognition (CVPR)},
    month     = {June},
    year      = {2026},
    pages     = {21486-21499}
}

@article{xie2026gmos,
    title     = {GMOS: Grounding Moving Object Segmentation in 3D Space and Time},
    author    = {Junyu Xie and Tengda Han and Weidi Xie and Andrew Zisserman},
    journal   = {arXiv preprint arXiv:2605.30352},
    year      = {2026}
}

@article{zhang2026tapip3d,
  title={Tapip3d: Tracking any point in persistent 3d geometry},
  author={Zhang, Bowei and Ke, Lei and Harley, Adam and Fragkiadaki, Katerina},
  journal={Advances in Neural Information Processing Systems},
  volume={38},
  pages={135284--135303},
  year={2026}
}

@INPROCEEDINGS{himor,
  author={Liang, Yiming and Xu, Tianhan and Kikuchi, Yuta},
  booktitle={2025 IEEE/CVF Conference on Computer Vision and Pattern Recognition (CVPR)}, 
  title={HiMoR: Monocular Deformable Gaussian Reconstruction with Hierarchical Motion Representation}, 
  year={2025},
  volume={},
  number={},
  pages={886-895},
  doi={10.1109/CVPR52734.2025.00091}}

@inproceedings{lin2026vista4d,
  title={Vista4d: Video reshooting with 4d point clouds},
  author={Lin, Kuan Heng and Liu, Zhizheng and Salamanca, Pablo and Kant, Yash and Burgert, Ryan and Xu, Yuancheng and Namekata, Koichi and Zhao, Yiwei and Zhou, Bolei and Goldblum, Micah and others},
  booktitle={Proceedings of the IEEE/CVF Conference on Computer Vision and Pattern Recognition},
  pages={32671--32682},
  year={2026}
}

@article{mao2026manifold4d,
  title={Manifold4D: Denoising on Point Cloud Rendered Manifolds for Video Re-shooting},
  author={Mao, Yongqi and Dai, Zijia and Liu, Zhishuo and Xu, Wei and Wang, Kaiwei and Meng, Guotao},
  journal={arXiv preprint arXiv:2608.28174},
  year={2026}
}
}

\clearpage
\setcounter{page}{1}
\maketitlesupplementary

\section{Method Details}
\subsection{Virtual Trajectory Details}
\label{sec:supp_traj}

\paragraph{Subject center and axes.}
For each frame $n$, we back-project the dynamic pixels and compute
the mean of the resulting 3D points $\mathcal{D}_n$. We then apply
a temporal Gaussian filter to obtain the subject center
$\mathbf{o}_n$. The vertical axis $\mathbf{u}$ is estimated from the
normal of the dominant scene plane. The horizontal axis $\mathbf{h}$
is obtained by projecting the right axis of the first source camera
onto the plane orthogonal to $\mathbf{u}$ and normalizing it. We use
these axes to construct the offset rotation
$\mathbf{R}_{\mathrm{off}}(\theta,\phi)$ defined in the main paper.

\paragraph{Viewing-angle deviation.}
For each frame, we compute the viewing-angle difference
$\gamma_n(\mathbf{p})$ at each dynamic point
$\mathbf{p}\in\mathcal{D}_n$, as defined in the main paper. We
summarize these differences by the smallest angle that covers 90\%
of the dynamic points in that frame. The trajectory-level deviation
$\delta(\theta,\phi)$ is the maximum of this frame-level value over
the input video.

\paragraph{Calibration.}
For a horizontal extent $\theta_{\max}$, we place $K$ azimuths
uniformly as
\begin{equation}
\theta_i=-\theta_{\max}
+\frac{2\theta_{\max}(i-1)}{K-1},
\qquad i=1,\ldots,K.
\end{equation}
The elevations alternate between $+\phi_{\mathrm{up}}$ and
$-\phi_{\mathrm{down}}$.

We first use bisection to find the largest upward and downward
elevation offsets at zero azimuth whose deviations do not exceed
$30^\circ$. We then apply a lower bound to the upward offset so that
the projected upper surface occupies at least one latent token, and
cap the downward offset using the estimated floor. If no floor is
detected, the floor-based cap is not applied. Finally, with the
elevations fixed, we use bisection to find the largest
$\theta_{\max}$ for which all planned trajectories satisfy
$\delta(\theta_i,\phi_i)\le 60^\circ$.

% \subsection{Hierarchical Motion Representation}
% \label{sec:supp_himor}
% Following HiMoR~\cite{himor}, motion is organized as a tree whose root is anchored to the world frame. Each node $n$ stores an $SE(3)$ trajectory relative to its parent $\mathrm{pa}(n)$, expressed as a linear combination of $M$ motion bases $\{\mathbf{B}_{m,t}\}$ shared among siblings:
% \begin{equation}
%     \mathbf{T}^{n}_{t}=\mathbf{T}^{\mathrm{pa}(n)}_{t}\sum_{m=1}^{M}v^{n}_{m}\,\mathbf{B}_{m,t}.
% \end{equation}
% Each Gaussian blends its $K$ nearest leaves as $\mathbf{T}_{i,t}=\sum_{k}w_{ik}\mathbf{T}^{k}_{t}$. The first-level bases are initialized by clustering the dynamic 3D tracks, and finer nodes are progressively inserted during optimization.

\section{Implementation Details}
\subsection{Computation Resource}
%time , shebei
For an 81-frame scene, generating six auxiliary view sequences at the resolution of 736×544 and performing geometric analysis and cross-view consistency verification takes approximately 3.1 hours on an NVIDIA A100 80GB GPU. Subsequent dataset preparation takes approximately 8 minutes per scene, while MoSca-based photometric optimization averages approximately 29 minutes, excluding scaffold construction and evaluation. While the optimization of HiMor takes around 45 minutes.

\subsection{Generation}
We run each generation model for 30 inference steps per view. Views
are generated starting from the two outermost trajectories, followed
by those that fill the largest remaining gaps. If a trajectory
collides with the scene or falls below the lowest source camera, we
set its elevation to zero.

\subsection{Covisible Mask of N3DV}
We construct the coverage mask for each test view and frame.
For each source frame (\texttt{cam00}), we back-project its depth map,
estimated by VGGT-$\Omega$ \cite{vggt-omega} and aligned to the dataset's world scale,
using the ground-truth camera intrinsics and extrinsics. We project the
resulting points into each test view
(\texttt{cam11}, \texttt{cam12}, \texttt{cam19}, and \texttt{cam20})
and rasterize them at the nearest integer pixel locations with a
z-buffer. Pixels receiving a valid projected point form the initial
binary support $C_{v,n}$.

To reduce small gaps caused by discrete projection, we apply
morphological closing with a $3\times3$ square kernel, take its union
with the original support, and dilate the result with a radius-15
elliptical kernel:
\begin{equation}
M_{v,n}^{\mathrm{Dil15}}
=
\operatorname{Dilate}_{B_{15}}
\left(
C_{v,n}\cup
\operatorname{Close}_{B_{3\times3}}(C_{v,n})
\right),
\label{eq:dil15}
\end{equation}
where $B_{15}$ is a $31\times31$ elliptical structuring element.
All operations are performed at the evaluation resolution of
$676\times507$.

The same masks are used for all methods and do not depend on their reconstructed geometry and generated views.
\begin{figure}
    \centering
    \includegraphics[width=1\linewidth]{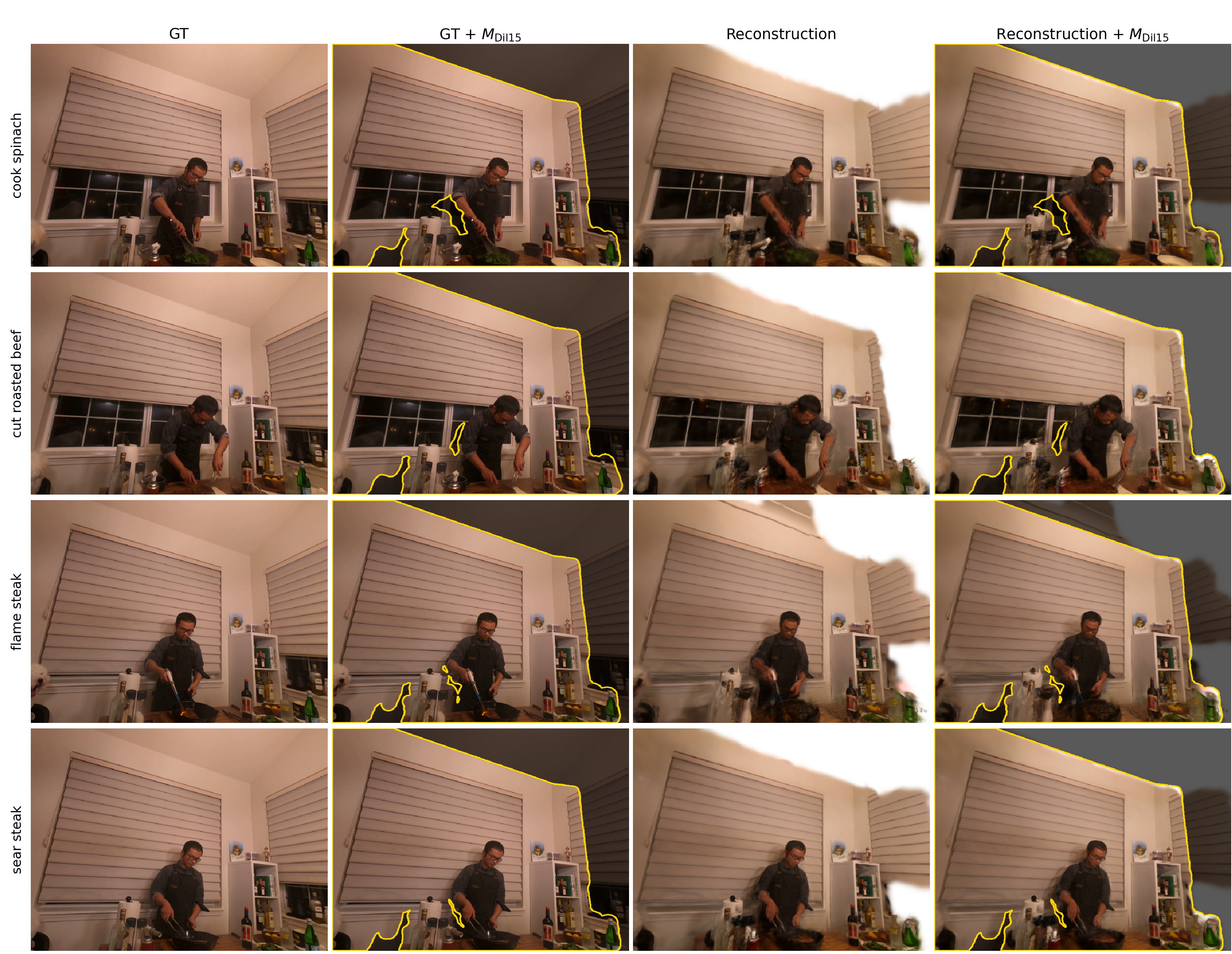}
    \caption{Visualization of the evaluation mask $M^{\mathrm{Dil15}}$ on N3DV.
  Regions outside the mask are darkened for display and the yellow curve marks the mask boundary;
  during evaluation, pixels outside $M^{\mathrm{Dil15}}$ are excluded from all metrics.}
    \label{fig:covmask}
\end{figure}
\section{Additional Experiment}

We adapt SparseCam4D\cite{pan2026sparsecam4d} to our single-real-view reconstruction setting by replacing its original view-generation pipeline with our precomputed generated sequences. For each scene, reconstruction training uses 81 real frames from cam00 and 486 generated frames from six additional viewpoints. We initialize the Gaussians using the first cam00 frame and its precomputed VGGT depth. We retain the released reconstruction settings, adapt the temporal configuration to 81 frames, and optimize for 30,000 iterations with a batch size of four. The generated-view distortion field remains enabled during training.

\begin{table}[t]
    \centering
    \caption{Quantitative results on N3DV for SparseCam4D and ours.}
    \label{tab:n3dv_add}
    \begin{tabular}{lccc}
        \toprule
        Method & mPSNR $\uparrow$ & mSSIM $\uparrow$ & mLPIPS $\downarrow$ \\
        \midrule
        SparseCam4D   &18.42	&0.640	&0.270 \\
        Ours + HiMor  &19.36	&0.672	&0.225 \\
        Ours + MoSca  &\textbf{20.34}	&\textbf{0.719}	&\textbf{0.208} \\
        \bottomrule
    \end{tabular}
\end{table}
\begin{figure}[t]
    \centering
    \includegraphics[width=\linewidth]{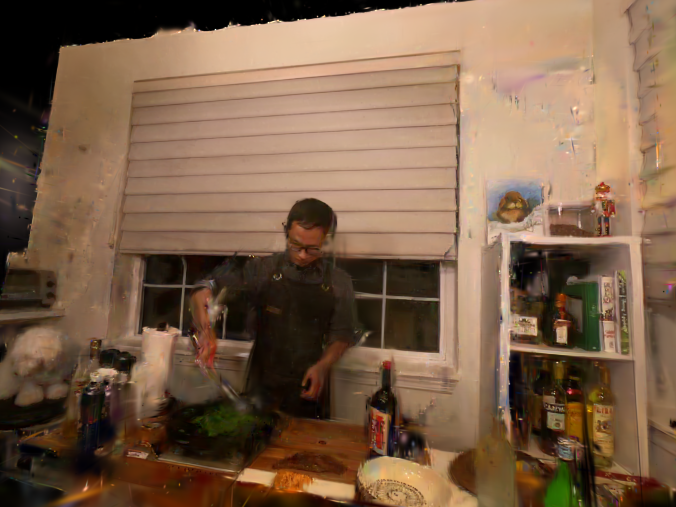}
    \caption{The qualitative result of adapted SparseCam4D.}
    \label{fig:sparsecam4d}
\end{figure}

Both the adapted SparseCam4D and our method use one real view and six
generated views. As shown in Table~\ref{tab:n3dv_add}, our method
achieves better results across all reported metrics on the four N3DV
scenes. The qualitative result in Fig.~\ref{fig:sparsecam4d} shows
blur and background artifacts in the SparseCam4D reconstruction.
These results indicate that, under the same monocular input setting,
our method makes more effective use of the generated views for
reconstruction.

\section{Visualization}
\subsection{The Inconsistency Absorption}
\begin{figure}[t]
    \centering
    \begin{minipage}[t]{0.48\linewidth}
        \centering
        \includegraphics[width=\linewidth]{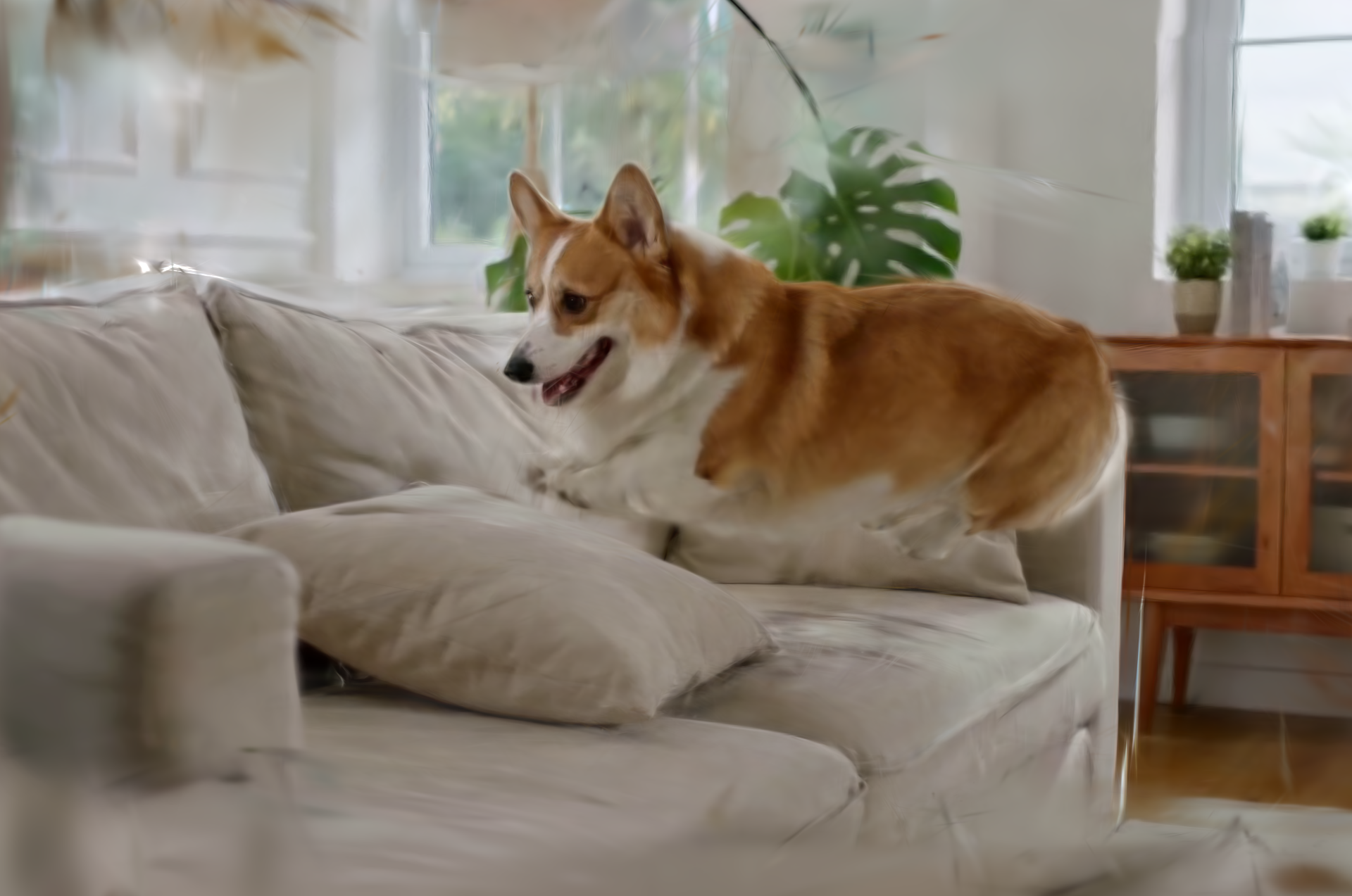}
        \small (a) Without Inconsistency Absorption
    \end{minipage}
    \hfill
    \begin{minipage}[t]{0.48\linewidth}
        \centering
        \includegraphics[width=\linewidth]{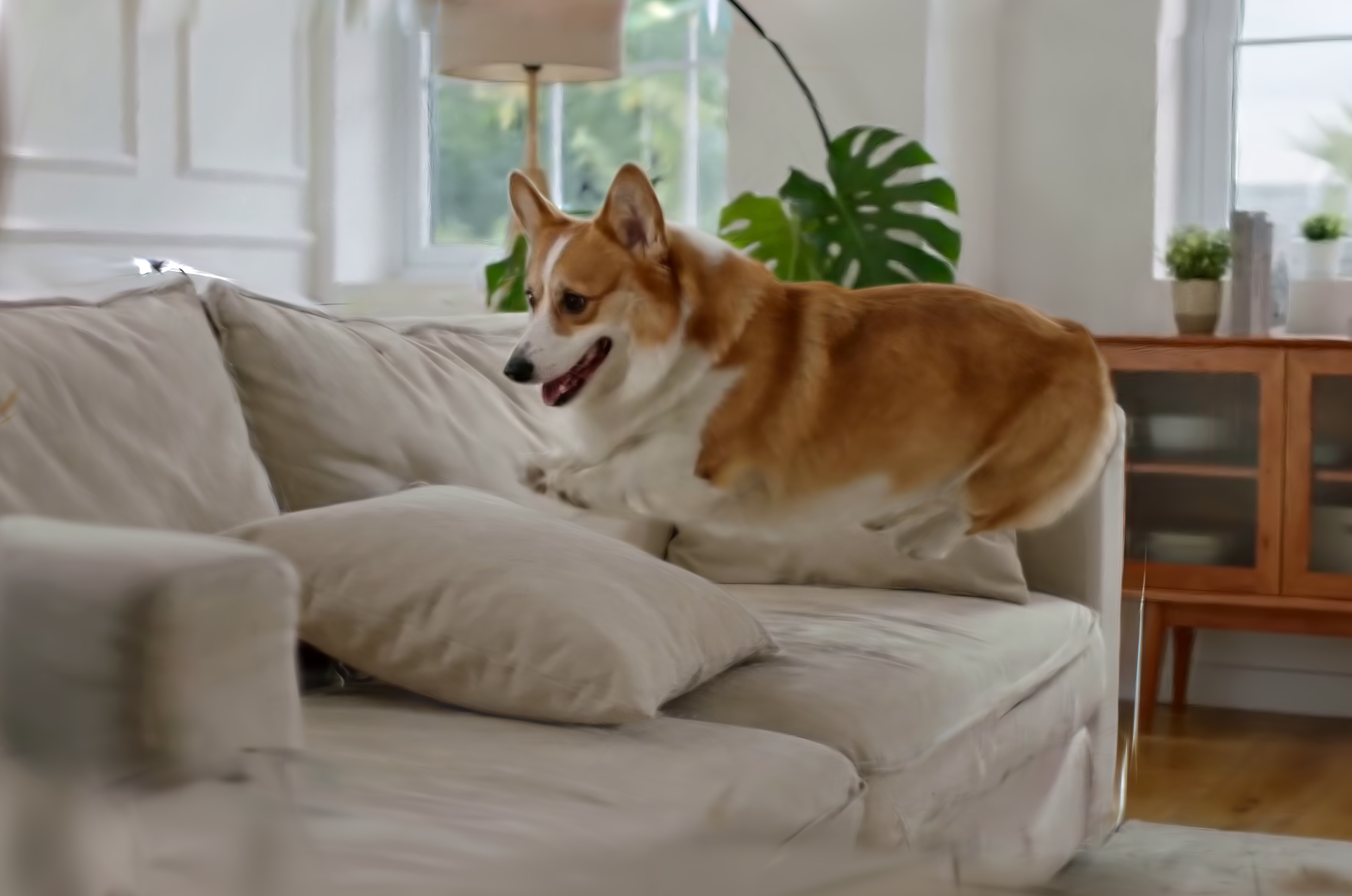}
        \small (b) With Inconsistency Absorption
    \end{minipage}
    \caption{The comparison between w/o inconsistency absorption module.}
    \label{fig:comparison_in_abs}
\end{figure}

As shown in Figure\ref{fig:comparison_in_abs}, without inconsistency absorption module, there are more artifacts around objects.

\end{document}